\documentclass[letterpaper]{article} 
\usepackage{aaai2027}  
\usepackage[hyphens]{url}  
\usepackage{graphicx} 
\usepackage{natbib}  
\usepackage{caption} 
\usepackage{subcaption} 
\usepackage{amsmath} 
\usepackage{amssymb} 
\usepackage{mathtools} 
\usepackage{algorithm}
\usepackage{algorithmic}

\usepackage{newfloat}
\usepackage{listings}
\DeclareCaptionStyle{ruled}{labelfont=normalfont,labelsep=colon,strut=off} 
\floatstyle{ruled}
\newfloat{listing}{tb}{lst}{}
\floatname{listing}{Listing}

\usepackage{booktabs}
\usepackage{multirow}
\usepackage{makecell}

\title{DartMoQP: A Unified Framework for Mixed-Precision Quantization and Pruning of Mixture-of-Experts Models}

\author{
    Zhaoning Zhang, Jiahui Wang, Zhongxing Li, Peng Qiao, Libo Zhang\corresponding
}
\affiliations{
    State Key Laboratory of Parallel and Distributed Processing,
    National University of Defense Technology, Changsha, China\\
    \{zhangzhaoning, zhanglibo\}@nudt.edu.cn
}

\begin{document}


\maketitle

\begin{abstract}
The massive parameter count of Mixture-of-Experts (MoE) models makes compression essential, yet existing methods either treat quantization and pruning as disjoint objectives or unify them through weight-space surrogates that break down under rotation and vector quantization, causing catastrophic accuracy degradation.
At ultra-low bit widths, which units to prune and how many bits the remaining units receive are one allocation question, not two. Pruning has no independent identity because its cost is a reconstruction error like any other: the error of replacing a unit's weights with zero.
We propose DartMoQP, a unified mixed-precision quantization and structured pruning framework at micro-expert granularity: 0-bit enters the candidate set as a regular bitwidth priced in the same proxy-loss space as quantization, and an exact dynamic program allocates the bit budget across micro-experts. The 0-bit price can be measured directly by zeroing or extrapolated from an approximation of the quantization loss; the framework is robust to this choice. Further designs include quantizer-matched sensitivity metrics; as a side benefit, mixed-precision allocation reduces seed-induced PPL variation under TurboQuant's random rotation.
Evaluated on five MoE models across 0.5--3 bpw (raw weight bits), DartMoQP achieves state-of-the-art performance; at 1 bpw, average downstream task scores rise from 0.30+ to 0.50+ on multiple models. Code is available at \url{https://github.com/zzningxp/DartMoQ}.
\end{abstract}


\begin{figure}[ht]
\centering
\includegraphics[width=0.96\columnwidth]{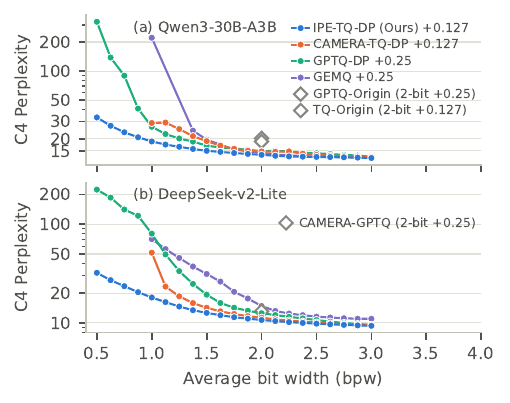}
\caption{Experimental results (C4 perplexity) in the range of 0.5--3.0 bpw (with +metadata) for Qwen3-30B-A3B and DeepSeek-v2-Lite.}
\label{fig:results_all}
\end{figure}

\begin{figure*}[ht]
\centering
\includegraphics[width=0.9\textwidth]{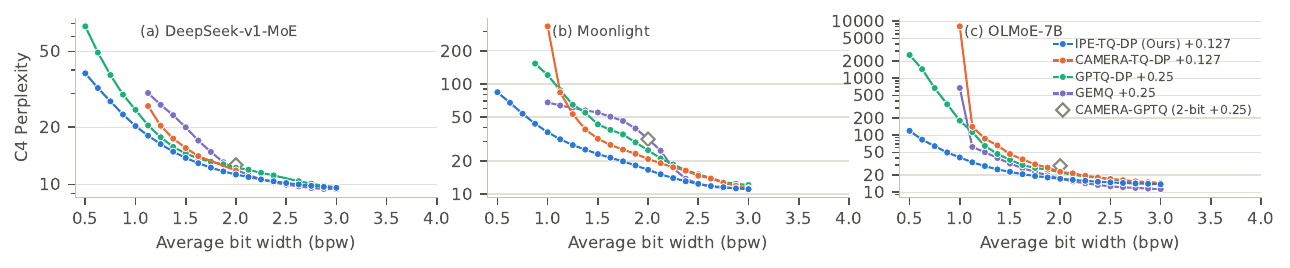}
\caption{Experimental results (C4 perplexity) of DeepSeek-v1-MoE, Moonlight, and OLMoE-7B.}
\label{fig:results_all_appendix}
\end{figure*}

\begin{figure*}[tp]
\centering
\includegraphics[width=0.9\textwidth]{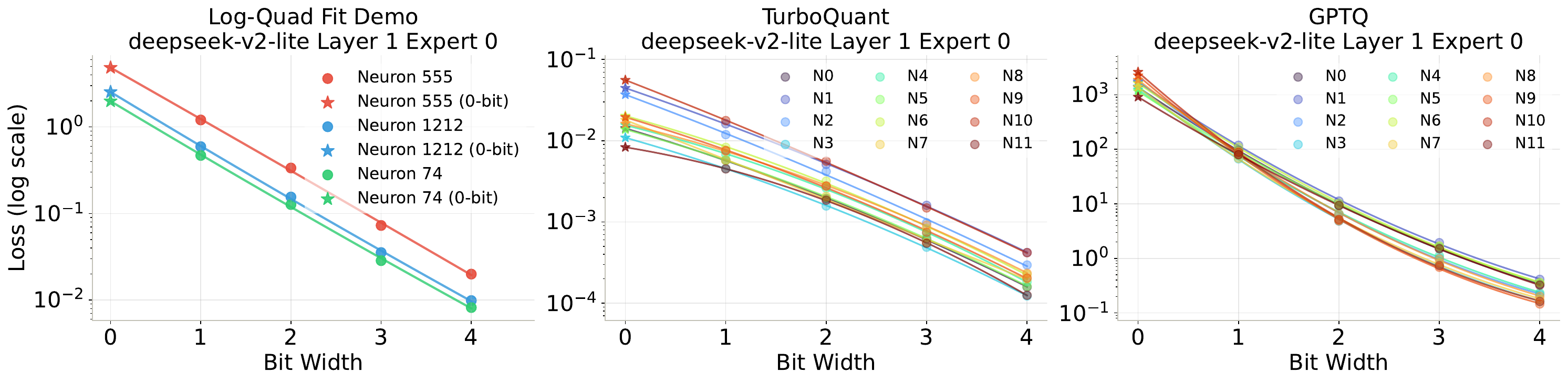}
\caption{Log-domain quadratic fitting of quantization loss for a typical DeepSeek-v2-Lite expert.}
\label{fig:log_quadratic_fit_a}
\end{figure*}

\section{Introduction}
Mixture-of-Experts (MoE) models have grown so large that even 8-bit quantization can easily exceed consumer-grade VRAM.

Mixed-precision quantization allocates more bits to critical experts and neurons and fewer to trivial units, minimizing accuracy loss under fixed bpw constraints\cite{xu2026camera,exquant2026,moequant2025,zhang2025dartmq}. This is especially effective for MoE architectures with multi-level heterogeneity: expert activation frequencies span orders of magnitude, and neuron importance varies sharply within experts.

\pagebreak[4]
Nevertheless, existing mixed-precision methods face two fundamental bottlenecks.


The first is the long-standing separation between quantization and pruning. Prior work has pursued unification along multiple paths: treating 0-bit as a candidate bitwidth in AutoML search\cite{vanbaalen2020bayesianbits,tang2020ajpq}, combining static quantization with dynamic expert pruning\cite{huang2025mc,huang2026dymoe}, or aligning both via Hessian-aware metrics\cite{liu2025mixpq,guo2025optimal}. Yet these routes share a common gap: 0-bit is either taken as a discrete search candidate without a continuous distortion model, or priced through weight-space second-order surrogates whose per-element sensitivity presupposes the static weight basis. The zeroing cost of a unit depends on its functional importance under the calibration distribution, not just weight magnitude; once rotation and vector quantization destroy that basis, such surrogates offer no reliable per-unit price. For an allocator that must compare 0-bit against 1--4 bit candidates within one budget, the 0-bit cost has to come from the quantizer's own distortion-rate curve. At ultra-low bit widths (<2 bpw), such methods leave trivial neurons at 1 bit instead of pruning them, and the accuracy cost is severe (cf.\ the collapsed baselines at 1.0 bpw in Table~\ref{tab:results_1bpw}). A second bottleneck is that single-loss search strategies fail to adapt across quantization paradigms; in particular, weight-space metrics lose all discriminative power under vector quantizers like TurboQuant\cite{turboquant2025}.


Through pilot studies, we uncover two key properties of MoE quantization that together break the above impasses. First and most consequential, the 0-bit cost can be priced in the same proxy-loss space as quantization: zeroing a unit is quantizing it to its only remaining codeword, so the cost is directly measurable at the zero reconstruction; and across representative per-row and vector quantizers, quantization loss is well fit by a quadratic function in the logarithmic domain (coefficients of determination consistently above 0.99 across neurons, experts, and layers, with a rate-distortion-theoretic motivation in Appendix \ref{app:quadratic_law}), so extrapolating the curve to bitwidth zero supplies the same price at no additional forward cost. Either way, the allocator obtains the price it needs to let pruning compete with quantization under a single budget. Second, different quantizers require different sensitivity metrics: for vector quantizers like TurboQuant, weight-space MSE fails entirely, and input manifold-aware loss (measuring quantization error's impact on forward outputs under calibration data) must be used instead.

Built on these insights, we propose DartMoQP, a unified mixed-precision quantization and structured pruning framework for MoE architectures operating at micro-expert granularity. Its core is a single search problem: 0-bit enters the candidate set as a regular bitwidth priced in the same proxy-loss space as quantization, and an exact dynamic program allocates bits across micro-experts under a global budget; the log-quadratic law supplies the default 0-bit price, and algorithm-matched sensitivity metrics make the same search applicable to per-row and vector quantizers alike. Reduced seed sensitivity for vector quantization emerges as a side benefit of mixed-precision allocation.

Our contributions are summarized as follows:
\begin{enumerate}
    \item We propose DartMoQP, a unified search framework that treats mixed-precision quantization and structured pruning as a single allocation problem over micro-experts: 0-bit is admitted as a regular candidate priced in the quantizer's own proxy-loss space, where pruning has no independent identity (zeroing a unit is quantizing it to the single codeword zero), and an exact dynamic program assigns the bit budget across micro-experts within each layer.
    \item We observe that this 0-bit price can be taken along two routes: direct, assumption-free measurement at the zero reconstruction, and extrapolation from a log-domain quadratic law that quantization loss follows across representative per-row and vector quantizers ($R^2>0.99$, with a rate-distortion-theoretic motivation); the latter is our default. The framework is robust to this choice. What matters is that 0-bit enters the loss space at all: removing it costs 15--30\% in proxy loss and renders sub-1.0 bpw structurally infeasible.
    \item We instantiate the search with algorithm-matched sensitivity metrics (input manifold-aware loss restores sensitivity discriminability for vector quantizers like TurboQuant) and evaluate on five MoE models across 0.5–3 bpw. DartMoQP achieves state-of-the-art performance with the largest gains at ultra-low bitrates: at 1 bpw, average downstream task scores rise from 0.30+ to 0.50+ on multiple models; where TurboQuant's seed-induced fluctuation is pronounced, mixed-precision allocation also reduces PPL variation as a side benefit.
\end{enumerate}

\begin{figure*}[htbp]
\centering
\includegraphics[width=0.9\textwidth]{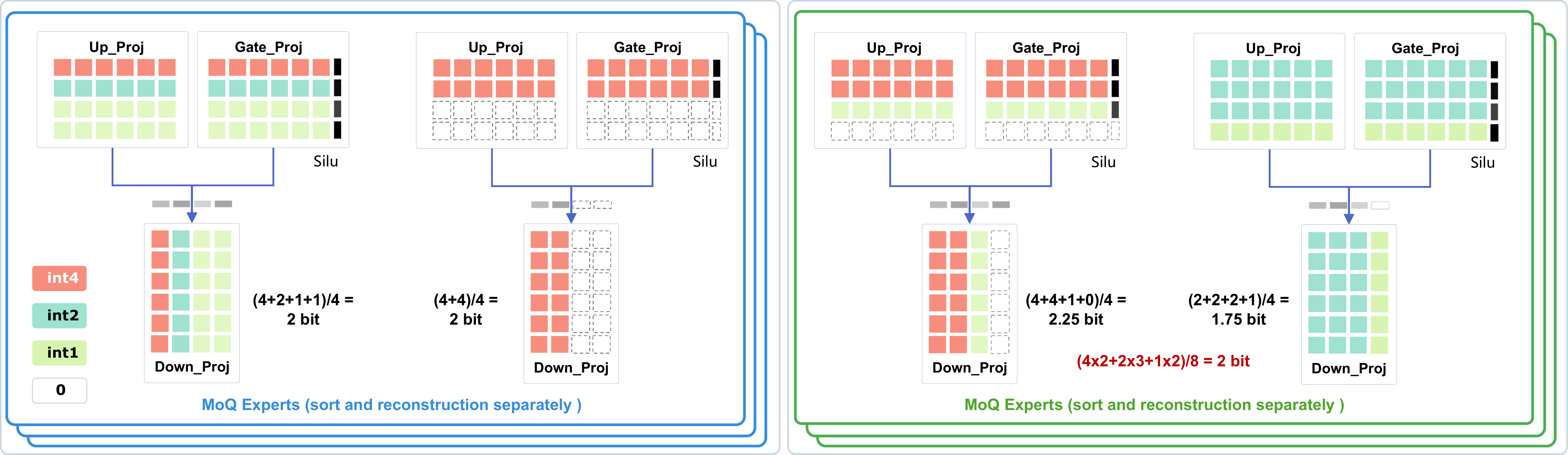}
\caption{DartMoQP framework quantization process diagram}
\label{fig:arch2}
\end{figure*}

\section{Related Work}

\subsection{Compression: Quantization or Pruning}
Quantization is the primary compression technique for LLMs\cite{zhou2024survey}. Per-row methods such as GPTQ\cite{gptq2022}, AWQ\cite{awq2024}, and SmoothQuant\cite{smoothquant2023} deliver 3-bit precision; rotation-based approaches like TurboQuant\cite{turboquant2025} and QuaRot\cite{quarot2024} handle outliers through orthogonal transformation.

For MoE models specifically, pruning and quantization have been studied separately. Expert-level pruning covers direct and partial pruning\cite{lu2024not,xie2024moe,yang2024moei2}, expert merging or decomposition\cite{li2024merge,gu2025delta}, dynamic activation scheduling\cite{liu2026alloc}, and micro-expert or tensor-level sparsity\cite{xu2026camera,dualsparsemoe2026icml}. On the quantization side, CAMERA\cite{xu2026camera} reaches micro-expert granularity but ranks by activation energy, with no continuous 0-bit cost and no bitwidth search of its own, and is reported only at 2 bpw; ExQuant\cite{exquant2026} and GEMQ\cite{gemq2026} never allocate below whole experts or to 0-bit; MxMoE\cite{mxmoe2025} assigns bitwidths per up/gate/down block from GPTQ candidate losses via integer programming, without micro-expert regrouping, 0-bit candidates, or structured pruning: we reproduce and compare it on DeepSeek-v2-Lite (Section~\ref{sec:experiments}). Activation- and frequency-aware ranking\cite{xie2025automated,eaquant2025}, routing-aware calibration\cite{moequant2025}, and dynamic precision switching\cite{liu2025flexquant} refine the expert-level allocation; QMoE\cite{frantar2023qmoe} takes GPT-family dense models to sub-1-bit uniform precision with dedicated kernels (no mixed precision, no pruning, no experts, hence not compared), and vector quantizers like TurboQuant\cite{turboquant2025} remain under-explored for MoEs.

\subsection{Unified Quantization and Pruning}
Combining pruning and quantization into a single framework is a long-standing pursuit. Pruning methods such as SparseGPT\cite{frantar2023sparsegpt} establish the importance metrics that unified approaches build upon, and OBC\cite{frantar2022obc} already solves the two jointly under a single second-order objective. At the system level, \textsc{MC}\cite{huang2025mc} and \textsc{DyMoE}\cite{huang2026dymoe} couple static mixed-precision with dynamic expert pruning; at the algorithm level, \textsc{MixPQ}\cite{liu2025mixpq} aligns the two through Hessian-aware metrics; earlier works like Bayesian Bits\cite{vanbaalen2020bayesianbits} and AJPQ\cite{tang2020ajpq} admit 0-bit as a discrete search candidate, with no continuous distortion model and no cross-expert budget; JSQ\cite{guo2024jsq} decides jointly but layer-wise on dense LLMs; and AMQ\cite{lee2025amq} automates the choice among 2/3/4-bit candidates. \textsc{OBR}\cite{guo2025optimal} inherits the OBC objective, restoring pruning and quantization errors in closed form within one Hessian quadratic, but its 0-bit price is a weight-space surrogate (the per-element sensitivity that rotation destroys), rather than the quantizer's distortion-rate curve at $b\!\to\!0$, and it presupposes mask, sparsity, bitwidths, and quantizer instead of allocating them; OBR and our allocator are thus orthogonal: an OBR-style restoration could run after our allocation, and its objective family is already covered by our GPTQ backends.

All these frameworks, however, use disjoint objectives or assume a static weight space where per-element sensitivity is well-defined. None model 0-bit loss continuously within the quantizer's own distortion-rate function, a gap that widens under vector quantizers like TurboQuant\cite{turboquant2025}. This work closes this gap by treating 0-bit as the natural $b\!=\!0$ boundary of a unified log-quadratic distortion law.

\section{Key Observations}

Three key observations underpin DartMoQP. Additional analyses on micro-expert granularity, sensitivity metric selection, and seed sensitivity are in Appendix \ref{app:loss_function}, \ref{app:block_convergence}, and \ref{app:seed_sensitivity}.

\begin{table*}[t]
\centering
\small
\setlength{\tabcolsep}{3pt}
\begin{tabular}{llcccccccccccc}
\toprule
Model & Method & Wiki $\downarrow$ & C4 $\downarrow$ & Avg. $\uparrow$ & ARC-C & ARC-E & PIQA & BoolQ & Wino & MNLI & Hella & MMLU \\
\midrule
DSv2 & GPTQ-Origin & 142.75 & 210.27 & 0.37 & 0.24 & 0.27 & 0.51 & 0.59 & 0.52 & 0.33 & 0.27 & 0.25 \\
DSv2 & TQ-Origin & 35.78 & 49.43 & 0.39 & 0.22 & 0.34 & 0.55 & 0.57 & 0.49 & 0.35 & 0.32 & 0.25 \\
DSv2 & GEMQ & 36.00 & 70.72 & 0.40 & 0.22 & 0.38 & 0.56 & \textbf{0.60} & 0.52 & 0.35 & 0.30 & 0.25 \\
DSv2 & CAMERA-TQ-DP & 37.79 & 51.51 & 0.38 & 0.23 & 0.32 & 0.55 & 0.57 & 0.50 & 0.34 & 0.31 & 0.26 \\
DSv2 & GPTQ-DP & 59.08 & 100.63 & 0.36 & 0.24 & 0.27 & 0.50 & 0.54 & 0.51 & 0.32 & 0.27 & 0.24 \\
DSv2 & IPE-TQ-DP & \textbf{8.83} & \textbf{18.26} & \textbf{0.50} & \textbf{0.37} & \textbf{0.67} & \textbf{0.67} & 0.49 & \textbf{0.58} & \textbf{0.39} & \textbf{0.50} & \textbf{0.36} \\
\midrule
Qwen3 & GPTQ-Origin & 4221.86 & 4872.95 & 0.35 & 0.25 & 0.27 & 0.52 & 0.41 & 0.51 & 0.34 & 0.26 & 0.25 \\
Qwen3 & TQ-Origin & 1514.08 & 1284.21 & 0.36 & 0.24 & 0.28 & 0.52 & 0.46 & 0.50 & 0.34 & 0.28 & 0.25 \\
Qwen3 & GEMQ & 179.96 & 221.59 & 0.40 & 0.25 & 0.37 & 0.58 & 0.55 & 0.53 & 0.35 & 0.30 & 0.25 \\
Qwen3 & CAMERA-TQ-DP & 18.77 & 29.06 & 0.61 & 0.44 & 0.70 & 0.67 & \textbf{0.82} & 0.63 & 0.56 & 0.52 & \textbf{0.52} \\
Qwen3 & GPTQ-DP & 15.82 & 26.34 & 0.53 & 0.34 & 0.59 & 0.66 & 0.73 & 0.64 & 0.39 & 0.56 & 0.31 \\
Qwen3 & IPE-TQ-DP & \textbf{10.95} & \textbf{18.73} & \textbf{0.63} & \textbf{0.47} & \textbf{0.74} & \textbf{0.69} & 0.79 & \textbf{0.68} & \textbf{0.57} & \textbf{0.60} & 0.47 \\
\midrule
DSv1 & GPTQ-Origin & 132.71 & 566.14 & 0.35 & 0.26 & 0.26 & 0.50 & 0.38 & 0.53 & 0.36 & 0.26 & \textbf{0.27} \\
DSv1 & TQ-Origin & 663.68 & 723.96 & 0.35 & 0.25 & 0.27 & 0.52 & 0.38 & 0.53 & 0.36 & 0.26 & 0.25 \\
DSv1 & GEMQ & $6.15{\times}10^7$$^\dag$ & $1.39{\times}10^8$$^\dag$ & 0.38 & 0.27 & 0.25 & 0.51 & 0.62 & 0.52 & 0.36 & 0.27 & 0.26 \\
DSv1 & CAMERA-TQ-DP & 278.70 & 573.56 & 0.35 & 0.25 & 0.26 & 0.52 & 0.38 & 0.51 & 0.36 & 0.27 & 0.24 \\
DSv1 & GPTQ-DP & 10.88 & \textbf{18.56} & 0.52 & \textbf{0.38} & 0.65 & \textbf{0.69} & 0.63 & 0.62 & 0.40 & \textbf{0.55} & \textbf{0.27}\\
DSv1 & IPE-TQ-DP & \textbf{9.96} & 20.58 & \textbf{0.52} & 0.37 & \textbf{0.68} & 0.66 & \textbf{0.69} & \textbf{0.62} & \textbf{0.40} & 0.50 & 0.25 \\
\midrule
Moon & GPTQ-Origin & 354.38 & 569.41 & 0.36 & 0.24 & 0.31 & 0.53 & 0.45 & 0.50 & 0.34 & 0.28 & 0.25 \\
Moon & TQ-Origin & 222.65 & 260.44 & 0.38 & 0.23 & 0.33 & 0.55 & 0.56 & 0.50 & 0.35 & 0.30 & 0.26 \\
Moon & GEMQ & 33.46 & 67.94 & 0.44 & 0.26 & 0.46 & 0.59 & 0.64 & 0.52 & \textbf{0.38} & 0.36 & 0.28 \\
Moon & CAMERA-TQ-DP & 249.48 & 333.55 & 0.38 & 0.22 & 0.34 & 0.55 & 0.56 & 0.50 & 0.35 & 0.30 & 0.25 \\
Moon & GPTQ-DP & 57.33 & 132.22 & 0.39 & 0.22 & 0.33 & 0.55 & 0.55 & 0.50 & 0.36 & 0.31 & 0.26 \\
Moon & IPE-TQ-DP & \textbf{14.87} & \textbf{36.87} & \textbf{0.48} & \textbf{0.33} & \textbf{0.61} & \textbf{0.63} & \textbf{0.64} & \textbf{0.55} & 0.34 & \textbf{0.45} & \textbf{0.30} \\
\midrule
OLMoE & GPTQ-Origin & 33766.75 & 18911.66 & 0.36 & 0.25 & 0.27 & 0.52 & 0.47 & 0.50 & 0.32 & 0.26 & 0.25 \\
OLMoE & TQ-Origin & 16508.11 & 8896.24 & 0.37 & 0.25 & 0.28 & 0.52 & 0.54 & 0.51 & 0.32 & 0.26 & 0.24 \\
OLMoE & GEMQ & 193.20 & 675.90 & 0.38 & 0.21 & 0.36 & 0.55 & 0.54 & 0.51 & 0.33 & 0.28 & 0.27 \\
OLMoE & CAMERA-TQ-DP & 16753.11 & 8156.68 & 0.37 & 0.26 & 0.29 & 0.52 & 0.57 & 0.50 & 0.32 & 0.26 & 0.26 \\
OLMoE & GPTQ-DP & 162.27 & 302.43 & 0.39 & 0.22 & 0.34 & 0.54 & 0.59 & 0.52 & 0.35 & 0.30 & 0.24 \\
OLMoE & IPE-TQ-DP & \textbf{22.59} & \textbf{42.14} & \textbf{0.48} & \textbf{0.34} & \textbf{0.57} & \textbf{0.63} & \textbf{0.62} & \textbf{0.58} & \textbf{0.37} & \textbf{0.43} & \textbf{0.29} \\
\bottomrule
\end{tabular}
\caption{Performance comparison of different methods on five MoE models at 1.0 bpw. CAMERA-TQ-DP and GPTQ-DP share our framework with DP search, micro-expert regrouping, and 0-bit candidates. Wino = Winogrande, Hella = HellaSwag.}
\label{tab:results_1bpw}
\vspace{0.3em}
\parbox{\textwidth}{\small $^\dag$The GEMQ result on DSv1 exhibits numerical divergence at this bitwidth and may not represent the method's true capability; downstream tasks do not collapse due to the approximate nature of perplexity (details in Appendix \ref{app:gemq_collapse}).}
\end{table*}

\subsection{A Common Loss Space for Quantization and Pruning}

The first observation is that unification requires no separate treatment of pruning: zeroing a unit is quantizing it to its only remaining codeword, zero, so the 0-bit loss is directly measurable as the loss at the zero reconstruction. The allocator can thus obtain the 0-bit price along two routes. The first route is direct measurement: zero the unit's weights and evaluate the same proxy loss on the calibration inputs (the very functional that prices the 1--4 bit candidates), so the measured price involves no modeling assumption and doubles as the assumption-free reference against which any cheaper price must be validated; its only cost is one extra forward evaluation per unit.

\begin{table*}[t]
\centering
\small
\setlength{\tabcolsep}{3pt}
\begin{tabular}{llcccccccccccc}
\toprule
Model & Method & Wiki $\downarrow$ & C4 $\downarrow$ & Avg. $\uparrow$ & ARC-C & ARC-E & PIQA & BoolQ & Wino & MNLI & Hella & MMLU \\
\midrule
DSv2 & GEMQ & 13.35 & 31.33 & 0.46 & 0.28 & 0.56 & 0.64 & 0.62 & 0.53 & 0.35 & 0.41 & 0.26 \\
DSv2 & CAMERA-TQ-DP & 8.98 & 14.22 & 0.60 & 0.44 & 0.72 & 0.72 & \textbf{0.77} & 0.64 & 0.44 & 0.64 & 0.43 \\
DSv2 & GPTQ-DP & 11.12 & 19.65 & 0.49 & 0.34 & 0.61 & 0.64 & 0.59 & 0.56 & 0.38 & 0.50 & 0.28 \\
DSv2 & IPE-TQ-DP & \textbf{7.32} & \textbf{12.61} & \textbf{0.61} & \textbf{0.48} & \textbf{0.77} & \textbf{0.73} & 0.72 & \textbf{0.66} & \textbf{0.46} & \textbf{0.66} & \textbf{0.44} \\
\midrule
Qwen3 & GEMQ & 10.91 & 19.50 & 0.62 & 0.52 & 0.81 & 0.71 & 0.82 & 0.63 & 0.44 & 0.54 & 0.50 \\
Qwen3 & CAMERA-TQ-DP & 12.28 & 18.87 & 0.68 & 0.56 & 0.81 & 0.73 & 0.85 & 0.68 & \textbf{0.66} & 0.48 & 0.63 \\
Qwen3 & GPTQ-DP & 11.24 & 16.74 & 0.49 & 0.28 & 0.44 & 0.66 & 0.70 & 0.63 & 0.40 & 0.53 & 0.29 \\
Qwen3 & IPE-TQ-DP & \textbf{9.62} & \textbf{14.98} & \textbf{0.72} & \textbf{0.60} & \textbf{0.84} & \textbf{0.78} & \textbf{0.86} & \textbf{0.70} & 0.65 & \textbf{0.70} & \textbf{0.63} \\
\midrule
DSv1 & GEMQ & 10.24 & 20.00 & 0.50 & 0.34 & 0.64 & 0.66 & 0.66 & 0.60 & 0.38 & 0.47 & 0.25 \\
DSv1 & CAMERA-TQ-DP & 9.56 & 15.57 & 0.56 & 0.40 & 0.69 & 0.70 & 0.72 & 0.68 & 0.41 & 0.61 & 0.27 \\
DSv1 & GPTQ-DP & 8.74 & \textbf{13.67} & 0.57 & 0.40 & 0.69 & 0.74 & 0.62 & 0.68 & \textbf{0.43} & \textbf{0.66} & 0.31 \\ 
DSv1 & IPE-TQ-DP & \textbf{8.02} & 13.77 & \textbf{0.59} & \textbf{0.44} & \textbf{0.75} & \textbf{0.74} & \textbf{0.73} & \textbf{0.68} & 0.40 & 0.64 & \textbf{0.31} \\
\midrule
Moon & GEMQ & 21.40 & 55.08 & 0.46 & 0.29 & 0.52 & 0.60 & 0.65 & 0.55 & \textbf{0.41} & 0.41 & 0.28 \\
Moon & CAMERA-TQ-DP & 17.36 & 31.79 & 0.52 & 0.36 & 0.64 & 0.68 & \textbf{0.67} & 0.57 & 0.38 & 0.51 & 0.34 \\
Moon & GPTQ-DP & 19.32 & 46.68 & 0.45 & 0.28 & 0.49 & 0.61 & 0.64 & 0.55 & 0.32 & 0.43 & 0.29 \\
Moon & IPE-TQ-DP & \textbf{9.99} & \textbf{23.27} & \textbf{0.55} & \textbf{0.43} & \textbf{0.71} & \textbf{0.71} & 0.65 & \textbf{0.57} & 0.35 & \textbf{0.58} & \textbf{0.43} \\
\midrule
OLMoE & GEMQ & 16.76 & 31.78 & 0.47 & 0.31 & 0.62 & 0.64 & 0.63 & 0.55 & 0.33 & 0.43 & 0.26 \\
OLMoE & CAMERA-TQ-DP & 33.46 & 46.65 & 0.52 & 0.38 & 0.61 & 0.68 & 0.65 & 0.59 & 0.40 & 0.54 & 0.29 \\
OLMoE & GPTQ-DP & 23.59 & 35.78 & 0.46 & 0.29 & 0.50 & 0.61 & 0.61 & 0.55 & 0.41 & 0.47 & 0.28 \\
OLMoE & IPE-TQ-DP & \textbf{15.10} & \textbf{22.78} & \textbf{0.58} & \textbf{0.44} & \textbf{0.69} & \textbf{0.71} & \textbf{0.69} & \textbf{0.66} & \textbf{0.44} & \textbf{0.59} & \textbf{0.38} \\
\bottomrule
\end{tabular}
\caption{Performance comparison of different methods on five MoE models at 1.5 bpw.}
\label{tab:results_15bpw}
\end{table*}

The second route is extrapolation, our default, as it reuses the already-measured 1--4 bit losses. Across representative per-row and vector quantizers, quantization loss is well fit by a quadratic function in the logarithmic domain (Figure \ref{fig:log_quadratic_fit_a}), consistently across neurons, experts, and layers:
\begin{equation}
    \log L_i(b) = p_i b^2 + q_i b + r_i,
\label{eq:log_quadratic}
\end{equation}
where $b$ is bitwidth, $L_i(b)$ is the proxy loss of the $i$-th neuron or micro-expert, and $p_i, q_i, r_i$ are fitting parameters. Coefficients of determination $R^2$ exceed 0.99 across all evaluated models and layers, as shown in Appendix Figure \ref{fig:log_r2_comparison}. This should be understood as a high-precision empirical approximation valid in the practical bitwidth range, not an exact mathematical identity; a rate-distortion-theoretic motivation is provided in Appendix \ref{app:quadratic_law}.

Extrapolating the fitted curve to bitwidth zero gives $\hat{L}_i(0)=\exp(r_i)$, a 0-bit price residing in the same continuous loss space as the 1--4 bit measurements, at zero additional forward cost. A simple conservative clipping safeguard is applied to a small fraction of low-sensitivity units whose extrapolated value falls below the measured 1-bit loss, ensuring the unified space is robust even for edge cases; see Appendix \ref{app:robust_extrapolation} for detailed analysis.

The two routes trade cost against assumption: measuring is the ground truth but spends one forward evaluation per unit; extrapolating adds no measurement but inherits the fit. In practice the choice is immaterial: their unit-wise prices are rank-consistent (units measured expensive to zero are also extrapolated expensive), and end-to-end allocations from either route are equivalent on all five models (Table \ref{tab:e1_zero_bit_source}). What does degrade results is pricing 0-bit from outside this loss space: by weight magnitude or activation statistics. The observation that carries the weight is thus not the fit itself, but that 0-bit can enter the same loss space at all.

\subsection{Input Manifold-Aware Sensitivity for Vector Quantization}

For per-row quantizers like GPTQ, weight-space metrics such as MSE or Hessian-weighted error correlate well with actual output degradation, because quantization error acts directly on the weight basis where neuron importance is naturally defined. For vector quantizers like TurboQuant, however, this assumption breaks down entirely. The core issue is TurboQuant's random orthogonal rotation step: after rotation, weight energy is spread nearly uniformly across dimensions (geometric isotropization), so per-element MSE becomes nearly identical across neurons and loses all discriminative power for sensitivity ranking.

This ambiguity can be resolved by anchoring the loss metric to the input distribution rather than the weight basis. Even after rotation, neurons that are more frequently activated by calibration inputs or contribute more to forward outputs remain more important. We observe that input manifold-aware metrics (which measure the projection of quantization error onto the input distribution direction) restore clear sensitivity heterogeneity across neurons, forming a reliable basis for mixed-precision allocation. A detailed comparison of sensitivity metrics is provided in Appendix \ref{app:loss_function}.

\subsection{Fine-Grained Slicing Enables Cross-Neuron Budget Transfer}

Mixed-precision allocation improves monotonically with slicing granularity: finer micro-experts let the search algorithm  reallocate bit budget from low-sensitivity units to high-sensitivity ones, where marginal gains from larger bitwidth are substantially larger. This motivates DartMoQP's neuron-level cross-expert search; we quantify its impact in Section~\ref{subsec:ablation}.

\begin{figure*}[t]
\centering
\begin{subfigure}[t]{0.48\textwidth}
\centering
\includegraphics[width=\textwidth]{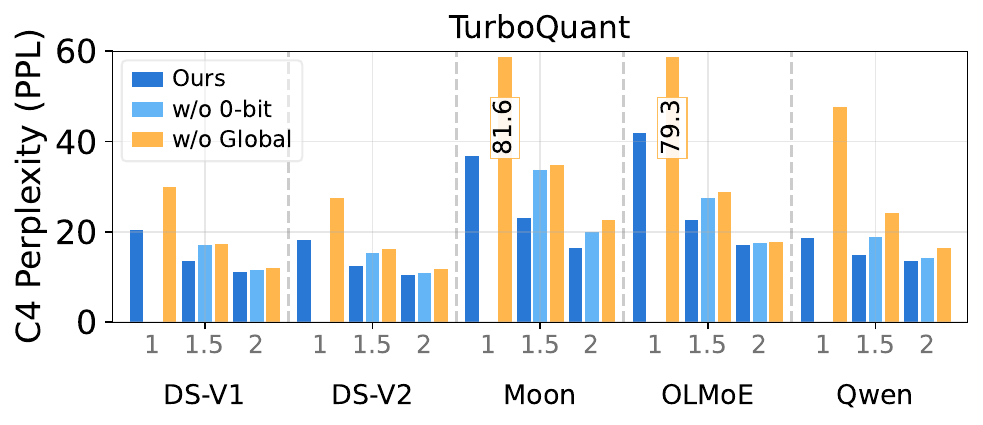}
\caption{Ablation of the pruning and search-space design choices under TurboQuant.}
\label{fig:ablation_0bit_prune_vs_disable_comparison}
\label{fig:global_vs_nonglobal_c4_turboquant_gptq}
\end{subfigure}
\hfill
\begin{subfigure}[t]{0.48\textwidth}
\centering
\includegraphics[width=\textwidth]{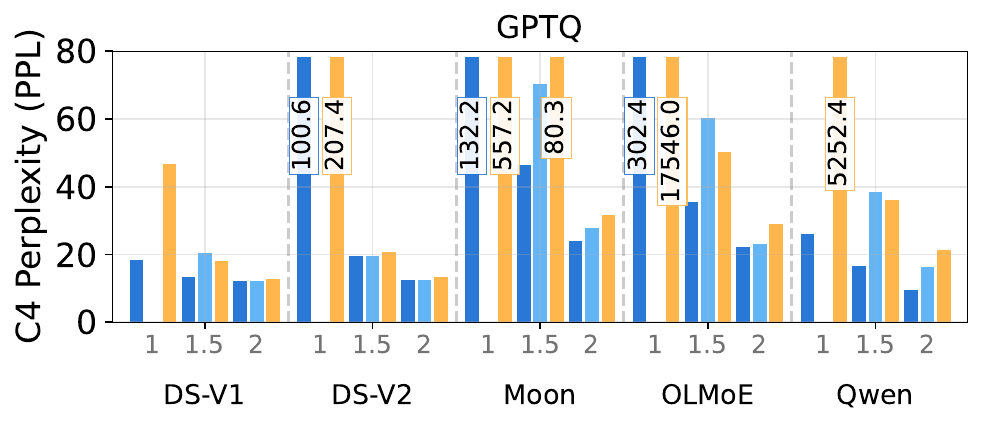}
\caption{The same ablation under GPTQ.}
\end{subfigure}

\begin{subfigure}[t]{0.48\textwidth}
\centering
\includegraphics[width=\textwidth]{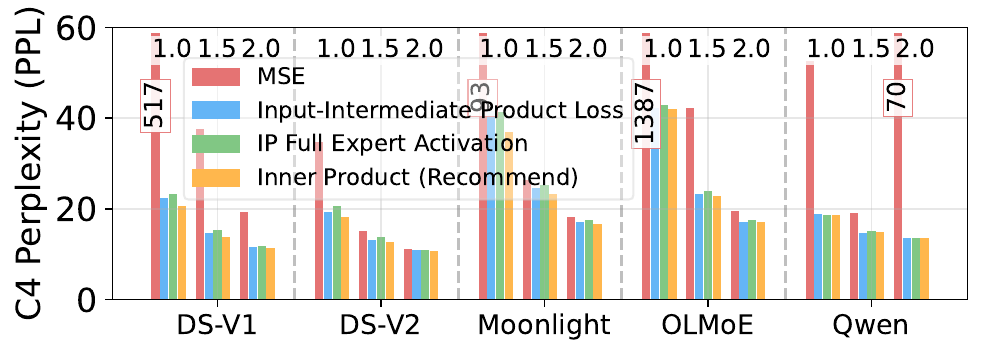}
\caption{PPL comparison of four different sensitivity metrics on C4 dataset.}
\label{fig:ablation_rank_mode_c4}
\end{subfigure}
\hfill
\begin{subfigure}[t]{0.48\textwidth}
\centering
\includegraphics[width=\textwidth]{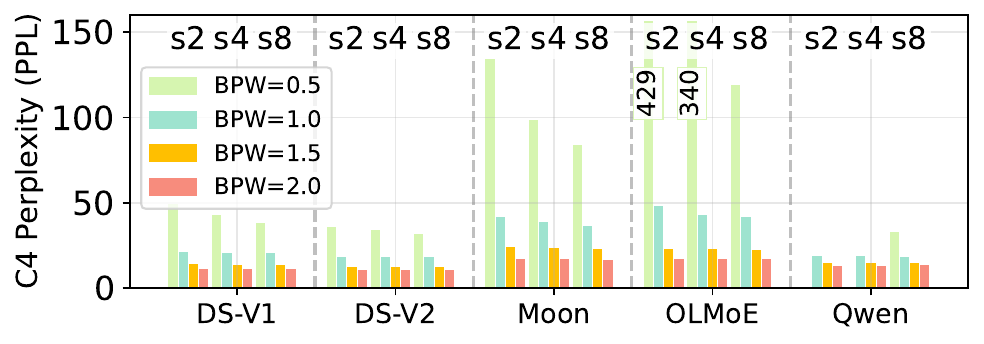}
\caption{PPL comparison of global DP schemes on C4 with different numbers of slices. Lower values are better.}
\label{fig:ablation_slices_num_c4_ppl}
\end{subfigure}
\caption{Ablation studies on C4: (a) the pruning and global-search ablation under TurboQuant, (b) the same ablation under GPTQ, (c) sensitivity metric choice, and (d) micro-expert granularity. Lower values are better.}
\label{fig:ablation_all}
\end{figure*}

\begin{table*}[t]
\centering
\small
\setlength{\tabcolsep}{3pt}
\begin{tabular}{llcccccccccc}
\toprule
 &  & \multicolumn{2}{c}{Extrapolated} & \multicolumn{2}{c}{Direct-0bit} & \multicolumn{2}{c}{None} & \multicolumn{2}{c}{Magnitude} & \multicolumn{2}{c}{Activation} \\
\cmidrule(lr){3-4} \cmidrule(lr){5-6} \cmidrule(lr){7-8} \cmidrule(lr){9-10} \cmidrule(lr){11-12}
Model & bpw & Wiki $\downarrow$ & C4 $\downarrow$ & Wiki $\downarrow$ & C4 $\downarrow$ & Wiki $\downarrow$ & C4 $\downarrow$ & Wiki $\downarrow$ & C4 $\downarrow$ & Wiki $\downarrow$ & C4 $\downarrow$ \\
\midrule
DSv2 & 0.50 & 13.86 & 33.11 & 12.78 & \textbf{31.39} & -- & -- & 52.91 & 83.24 & 14.45 & 36.44 \\
 & 0.75 & 10.88 & 24.67 & 10.24 & \textbf{23.38} & -- & -- & 39.55 & 57.91 & 11.57 & 28.23 \\
 & 1.00 & 9.18 & 18.96 & 8.78 & \textbf{18.20} & 37.33 & 50.72 & 32.68 & 46.63 & 9.77 & 22.35 \\
 & 1.50 & 7.50 & \textbf{13.00} & 7.38 & 13.07 & 8.68 & 15.86 & 10.23 & 15.70 & 7.92 & 15.47 \\
 & 2.00 & 6.87 & \textbf{10.87} & 6.79 & 10.92 & 7.07 & 11.31 & 7.45 & 11.26 & 7.04 & 12.19 \\
\midrule
Qwen3 & 0.50 & 15.27 & 33.18 & 14.34 & \textbf{31.87} & -- & -- & 1398.43 & 1154.82 & 15.15 & 32.53 \\
 & 0.75 & 12.26 & 23.30 & 11.99 & \textbf{23.05} & -- & -- & 470.45 & 372.13 & 12.28 & 23.59 \\
 & 1.00 & 10.95 & \textbf{18.73} & 10.91 & 18.94 & 1667.63 & 1364.37 & 166.81 & 182.20 & 11.12 & 19.52 \\
 & 1.50 & 9.62 & \textbf{14.98} & 9.58 & 15.10 & 11.30 & 18.91 & 12.06 & 17.95 & 9.68 & 15.26 \\
 & 2.00 & 9.27 & 13.60 & 9.06 & \textbf{13.50} & 9.63 & 14.42 & 9.91 & 14.29 & 9.12 & 13.59 \\
\midrule
DSv1 & 0.50 & 16.47 & 40.03 & 14.81 & \textbf{36.90} & -- & -- & 946.13 & 1522.20 & 17.16 & 43.62 \\
 & 0.75 & 12.70 & 27.99 & 11.84 & \textbf{27.05} & -- & -- & 11379.70 & 8252.92 & 13.60 & 33.70 \\
 & 1.00 & 10.41 & 21.25 & 9.97 & \textbf{20.75} & 615.90 & 623.88 & 630.73 & 634.12 & 11.41 & 26.71 \\
 & 1.50 & 8.20 & \textbf{14.31} & 8.10 & 14.35 & 9.32 & 17.23 & 14.52 & 25.45 & 8.90 & 18.15 \\
 & 2.00 & 7.29 & \textbf{11.47} & 7.28 & 11.62 & 7.46 & 11.80 & 7.89 & 11.78 & 7.70 & 13.70 \\
\midrule
Moon & 0.50 & 32.04 & 106.87 & 25.91 & \textbf{95.21} & -- & -- & 261.97 & 391.48 & 26.76 & 103.15 \\
 & 0.75 & 20.69 & 60.78 & 18.97 & \textbf{58.58} & -- & -- & 216.44 & 280.19 & 19.68 & 67.15 \\
 & 1.00 & 15.93 & \textbf{37.58} & 15.17 & 40.07 & 221.93 & 271.27 & 216.49 & 267.88 & 15.67 & 43.03 \\
 & 1.50 & 10.47 & \textbf{24.44} & 10.21 & 25.65 & 15.96 & 35.40 & 17.89 & 35.24 & 10.46 & 26.30 \\
 & 2.00 & 8.13 & \textbf{17.32} & 8.11 & 18.08 & 9.21 & 21.05 & 9.54 & 20.82 & 8.18 & 18.77 \\
\midrule
OLMoE & 0.50 & 50.20 & 122.35 & 41.65 & \textbf{90.01} & -- & -- & 21509.97 & 14292.87 & 61.22 & 116.69 \\
 & 0.75 & 30.72 & 61.10 & 27.60 & \textbf{54.69} & -- & -- & 18337.88 & 11815.03 & 33.54 & 62.73 \\
 & 1.00 & 22.42 & 40.05 & 21.74 & \textbf{39.11} & 18754.03 & 9228.39 & 18224.50 & 8983.02 & 23.54 & 40.66 \\
 & 1.50 & 15.43 & \textbf{23.25} & 15.90 & 24.31 & 18.62 & 28.01 & 41.59 & 60.82 & 15.36 & 23.30 \\
 & 2.00 & 12.33 & 17.38 & 12.71 & 18.39 & 13.03 & 18.02 & 16.29 & 22.08 & 12.25 & \textbf{17.24} \\
\bottomrule
\end{tabular}
\caption{End-to-end 0-bit loss source ablation: Wiki/C4 PPL when the DP search prices the 0-bit candidate with the extrapolated fit (the default), directly measured zeroing loss, no 0-bit option, or standard magnitude and activation pruning scores. -- marks sub-1.0 bpw targets, which are structurally infeasible without 0-bit candidates.}
\label{tab:e1_zero_bit_source}
\end{table*}

\section{DartMoQP Unified Framework}
We propose DartMoQP, a unified mixed-precision quantization and structured pruning framework for MoE architectures operating at micro-expert granularity. Its core is a single allocation problem: 0-bit enters the candidate set as a regular bitwidth priced in the same proxy-loss space as quantization (under this loss, pruning has no independent identity, since zeroing a unit is quantizing it to the single codeword zero), and an exact dynamic program allocates the budget across micro-experts. The log-quadratic law supplies the default 0-bit price, and quantizer-matched sensitivity metrics make the same search applicable across per-row and vector quantizers. Reduced seed sensitivity on vector-quantized models emerges as a side benefit when sensitivity distributions are highly skewed.

\subsection{Overall Framework Architecture}
DartMoQP is a mixed-precision quantization framework for MoE architectures with global micro-expert-level bit budget reallocation, enabling cross-expert bit allocation optimization. The basic allocation unit is the micro-expert: within each expert, neurons are sorted by sensitivity and reconstructed into fixed-size micro-experts (typically 2, 4, or 8 per expert), so bitwidth can be adjusted at sub-expert granularity to exploit intra-expert heterogeneity.

DartMoQP adopts a modular pipeline: neuron-level multi-bit quantization loss via input manifold-aware evaluation; the 0-bit cost as the $b\to 0$ boundary of the log-domain quadratic fit, with directly measured zeroing as an equivalent alternative; exact mixed-precision search via quantizer-agnostic global dynamic programming; and a storage-oriented deployment scheme with a functional prototype kernel.

Pruned units require no quantization metadata (no scales, zero points, norms, or codebook entries), unlike conventional quantization which always carries per-group overhead. Throughout, the budget is defined in raw weight bits, counting a pruned unit as zero and a quantized unit as its bitwidth; the metadata savings therefore lower total storage rather than buy additional raw bits, which makes comparison under a raw-bpw budget a conservative one for DartMoQP.

\subsection{Input Manifold-Aware Sensitivity Evaluation}
DartMoQP uses input manifold-aware evaluation, which measures quantization error's impact on forward outputs over calibration data rather than just weight-space changes. For GPTQ, we use its Hessian-aware loss; for TurboQuant, we use input manifold-aware inner product loss to handle rotation-induced sensitivity ambiguity.

\subsubsection{Quantization Loss and Local Output Error}
For FFN linear projection, local output error is:
\begin{equation}
\begin{aligned}
\mathcal{L}_{\mathrm{out}}
&= \frac{1}{n}\|XW-X\hat{W}\|_F^2 \\
&= \operatorname{tr}\left((W-\hat{W})^\top C_X (W-\hat{W})\right),
\end{aligned}
\label{eq:loss_output}
\end{equation}
where $C_X$ is the empirical second-moment matrix (uncentered covariance) of the input, showing output error is weighted by input distribution.

\subsubsection{Sensitivity Evaluation for GPTQ and TurboQuant}
GPTQ's per-row quantization uses calibration input for error compensation, so we use its Hessian-aware loss. For TurboQuant, random rotation makes weight MSE ineffective, so we use input manifold-aware inner product loss:
\begin{equation}
\mathcal{L}_{\mathrm{TQ}}(w_i,\hat{w}_i^b)
=
\mathbb{E}_{x\sim\mathcal{D}_{\mathrm{calib}}}
\left[
\left|x^\top e_i^b\right|
\right],
\label{eq:tq_loss}
\end{equation}
where $e_i^b = w_i - \hat{w}_i^b$ is the quantization error vector of the $i$-th neuron at $b$ bits. This metric measures the projection of quantization error onto the input distribution direction, which restores sensitivity discriminability under rotation.


\subsection{Quantizer-Agnostic Global Dynamic Programming Search}
Direct enumeration of all bit allocation combinations is infeasible, so we design a quantizer-agnostic dynamic programming (DP) algorithm that operates at the micro-expert level. The search is global across experts within each layer, with the per-layer budget set by the target bpw.

Two design choices jointly structure the search space. First, \emph{neuron-level sorting and micro-expert reconstruction}: within each expert, neurons are sorted by sensitivity and grouped into fixed-size micro-experts. This serves two purposes: (a)~it reduces the DP state count from per-neuron to per-micro-expert, cutting search and memory costs by roughly the slice factor; (b)~because neurons within a micro-expert are adjacent in the sorted order, forcing them to share a bitwidth introduces only negligible accuracy loss; an ablation on slice count (Figure~\ref{fig:ablation_slices_num_c4_ppl}) shows diminishing returns beyond 4--8 micro-experts per expert. 

Second, a \emph{non-increasing allocation constraint} along the globally sorted micro-expert sequence serves deployment regularity: micro-experts sharing a bitwidth stay contiguous and can be merged into dense blocks. The DP itself is polynomial for this multiple-choice problem (it avoids the exponential enumeration of all bitwidth combinations), and the constraint further shrinks the state space rather than being what makes the search tractable. This constraint is well-justified empirically: sensitivity rankings are largely consistent across bitwidths, so optimal allocations rarely violate monotonicity. The algorithm proceeds in four stages: within-expert neuron sorting and micro-expert reconstruction, global micro-expert ranking by sensitivity weighted with expert activation rate, DP search with non-increasing allocation constraints, and optimal scheme backtracking.

We define $dp[i][w][b]$ as the minimum cumulative loss after processing the first $i$ micro-experts using $w$ total bits, where the $i$-th micro-expert is assigned $b$ bits. The state transition is:
\begin{equation}
\begin{multlined}
dp[i+1][w + b][b] = \min_{b_{\text{prev}} \geq b} \Bigl( dp[i][w][b_{\text{prev}}] + \mathcal{L}[i+1][b] \Bigr),
\end{multlined}
\label{eq:dp_transition}
\end{equation}
where $\mathcal{L}[i][b]$ is the precomputed loss of assigning $b$ bits to the $i$-th micro-expert, and the constraint $b \leq b_{\text{prev}}$ enforces non-increasing bit allocation along the sorted micro-expert sequence for deployment regularity.
Further discussion is provided in Appendix \ref{app:dynamic_programming_search}.

\section{Experiments}\label{sec:experiments}
\subsection{Experimental Settings}
We evaluate DartMoQP on five open-source MoE models: DeepSeek-v1-MoE (16B-A3B), DeepSeek-v2-Lite (16B-A3B), Moonlight (16B-A3B), OLMoE-7B (7B-A1B), and Qwen3-30B-A3B.

\paragraph{Baseline methods.} We compare against three categories of baselines:
(1) \textit{Uniform-precision baselines}: GPTQ-Origin \cite{gptq2022} and TQ-Origin \cite{turboquant2025}. As static allocation methods without mixed-precision search, they only work at integer bitwidths (e.g., 1 or 2 bpw) and are not applicable to fractional targets like 1.5 bpw.

(2) \textit{CAMERA static baselines}: CAMERA-GPTQ and CAMERA-TQ, using CAMERA's\cite{xu2026camera} energy-based ranking for expert-level allocation without search. CAMERA-TQ is our extension to TurboQuant. The original CAMERA method is designed for and only supports 2 bpw operation (it lacks 0-bit support), so we report these two baselines only at 2 bpw as industrial reference points.

(3) \textit{Mixed-precision search baselines}: GEMQ\cite{gemq2026}, CAMERA-TQ-DP. GEMQ is an expert-level mixed-precision method with its own metric and GPTQ quantization. CAMERA-TQ-DP pairs CAMERA's energy-based ranking with the TurboQuant backend inside our global DP search. CAMERA itself contributes only the importance criterion, originally demonstrated at 2 bpw, and allocates no bitwidths; the search, the micro-expert regrouping, and the 0-bit candidates are ours, so the same criterion is evaluated across the full 0.5--3.0 bpw range and the comparison isolates the effect of the sensitivity metric.

Our two methods: \textbf{GPTQ-DP} (GPTQ backend with Hessian-aware loss) and \textbf{IPE-TQ-DP} (TurboQuant backend with inner-product error, IPE), both using the same global DP search with unified 0-bit modeling.

All methods use the same Wikitext-2 calibration dataset consistent with prior work, more detailed in Appendix \ref{app:calibration_dataset}.
We divide each expert into 8 micro-experts, allocate bitwidths from $\{0,1,2,3,4\}$ bits, and report perplexity (PPL) on WikiText-2 and C4 (lower is better), plus accuracy on 8 downstream tasks and their average (Avg., higher is better).

\paragraph{Quantization details.} Both GPTQ and TurboQuant use a group size of 128. GPTQ stores two FP16 quantization parameters per group (scale and zero point), adding 0.25 bpw of metadata, and TurboQuant stores one FP16 norm per group plus shared codebooks, adding 0.127 bpw. In Figure~\ref{fig:results_all} and its appendix counterpart (Figure~\ref{fig:results_all_appendix}), the '+X' suffix on each legend entry denotes the metadata bits a method adds on top of the raw weight bits.

A practical advantage of unified modeling is that pruned units incur no quantization parameter overhead (no scales, zero points, or codebook entries), so the total storage of a DartMoQP model is lower at the same raw-weight-bit target. All methods are evaluated under the same raw weight bpw target, making this a genuine advantage of the unified approach rather than an unequal comparison.

All experiments run on a single NVIDIA RTX 5090 GPU with 32GB VRAM. The deployment scheme and the prototype inference kernel for the resulting mixed-precision models are described in Section~\ref{subsec:deployment}.

\subsection{Main Experimental Results}

Figures \ref{fig:results_all} and \ref{fig:results_all_appendix} show C4 perplexity across the 0.5--3.0 bpw range for all five evaluated models. IPE-TQ-DP attains the lowest C4 perplexity at the ultra-low end, and the gap to the baselines widens as bitwidth decreases; at 1.5 and 2.0 bpw it attains the lowest Wiki and C4 perplexity on all five models except for Wiki on OLMoE-7B at 2.0 bpw, while keeping the highest downstream average on at least four of the five models (Tables \ref{tab:results_15bpw} and \ref{tab:results_2bpw}). Detailed downstream task results at three representative bitwidths are reported below.

At 1.0 bpw (Table \ref{tab:results_1bpw}), IPE-TQ-DP achieves the highest average score on four of the five models, with most improving from the 0.30--0.39 range to 0.47--0.63; on DeepSeek-v1-MoE it trails our GPTQ-DP variant by 0.002 (0.521 vs.\ 0.523). On Qwen3-30B-A3B, IPE-TQ-DP attains the highest average among all compared methods (0.63). GEMQ, lacking intra-expert pruning and 0-bit support, collapses on several models at this bitwidth.
At 1.5 bpw (Table \ref{tab:results_15bpw}), IPE-TQ-DP again has the highest average on both models: Qwen3-30B-A3B reaches 0.72 average, and DeepSeek-v2-Lite edges out CAMERA-TQ-DP (0.61 vs.\ 0.60 average, 12.61 vs.\ 14.22 C4 PPL).
At 2.0 bpw (Table \ref{tab:results_2bpw}), IPE-TQ-DP still leads. Qwen3-30B-A3B reaches 0.757 average (MMLU 0.763), while DeepSeek-v2-Lite achieves 0.667.

We also reproduce MxMoE\cite{mxmoe2025} on DeepSeek-v2-Lite, with calibration and evaluation aligned to its protocol. MxMoE reaches 6.98 WikiText-2 perplexity and 0.61 average downstream accuracy, while DartMoQP reaches 6.32 and 0.67 with roughly $7\times$ faster preparation. The two final models occupy comparable storage (5.400 vs.\ 5.212 GiB, 2.95 vs.\ 2.85 bpw over all parameters).

These results show that DartMoQP's unified quantization-pruning modeling and input manifold-aware sensitivity evaluation are effective across the full bitwidth range, with the most pronounced advantages at ultra-low bitrates.

\begin{table}[t]
\centering
\small
\begin{tabular}{lcccccc}
\toprule
\multirow{3}{*}{Seed} & \multicolumn{2}{c}{\makecell{Fixed-bit TQ \\ (2 slices)}} & \multicolumn{2}{c}{\makecell{Fixed-bit TQ \\ (8 slices)}} & \multicolumn{2}{c}{\makecell{IPE-TQ-DP \\ (ours)}} \\
\cmidrule(lr){2-3} \cmidrule(lr){4-5} \cmidrule(lr){6-7}
 & Wiki $\downarrow$ & C4 $\downarrow$ & Wiki $\downarrow$ & C4 $\downarrow$ & Wiki $\downarrow$ & C4 $\downarrow$ \\
\midrule
0 & 24.30 & 33.81 & 23.94 & 33.59 & 7.33 & 11.44 \\
42 & 11.76 & 16.50 & 11.62 & 16.67 & 7.28 & 11.46 \\
84 & 13.47 & 22.13 & 13.32 & 22.09 & 7.35 & 11.47 \\
126 & 15.61 & 23.11 & 15.65 & 23.04 & 7.30 & 11.42 \\
168 & 21.98 & 32.43 & 21.30 & 32.16 & 7.32 & 11.45 \\
210 & 11.72 & 18.98 & 11.61 & 18.72 & 7.32 & 11.48 \\
\bottomrule
\end{tabular}
\caption{Effect of TurboQuant rotation seeds on quantization stability (DeepSeek-v1-MoE, 2.0 raw bpw).}
\label{tab:seed_stability}
\end{table}

\subsection{Ablation Experiments}
\label{subsec:ablation}

\paragraph{Unified 0-bit pruning.} By extrapolating 0-bit pruning loss from the log-domain quadratic fit, DartMoQP avoids manual penalty coefficients and unifies pruning with quantization in a single loss space.

Figure \ref{fig:ablation_0bit_prune_vs_disable_comparison} compares C4 PPL with and without 0-bit pruning at 1.5 and 2.0 bpw, and Table \ref{tab:e1_zero_bit_source} extends the comparison to bitrates down to 0.5 bpw on all five models. The benefit is bitrate-dependent: at ultra-low bitrates, pruning is essential (below 1.0 bpw the target budget is structurally infeasible without pruned units, and at 1.0 bpw removing pruning collapses four of the five models); at 1.5 bpw disabling pruning costs 14--52\% Wiki PPL across models, at 2.0 bpw 2--13\%, and the effect keeps diminishing as most neurons already have sufficient precision.

The same grid ablates the source of the 0-bit price. Direct measurement and the extrapolated fit stay close end to end on all five models, showing that the framework is robust to this choice, while standard pruning scores are not substitutes for a loss-space price: magnitude prunes the wrong units at low bitrates and collapses alongside removing 0-bit at 1.0 bpw, and activation remains usable but consistently behind Direct. What the search needs from a 0-bit price is rank consistency and the right order of magnitude; both loss-space routes provide this.

\paragraph{Input manifold-aware loss.} Figure \ref{fig:ablation_rank_mode_c4} compares several slice sensitivity metrics under TurboQuant, including weight MSE, input-intermediate product loss, inner product loss with activation weighting, and the inner product loss used in this paper. Replacing weight MSE with the inner product metric improves sensitivity distinguishability, and in end-to-end evaluation raises average downstream scores by 0.15--0.25 at 1 bpw by enabling the search to reliably identify high-sensitivity neurons.

\paragraph{Cross-expert global DP vs.\ same-expert allocation.} The default approach allocates uniform bitwidth within each expert based on its rank. DartMoQP instead sorts micro-experts globally across all experts (weighted by activation rate) and jointly optimizes via DP. Figure \ref{fig:global_vs_nonglobal_c4_turboquant_gptq} shows that cross-expert global DP reduces C4 PPL at every bitrate, with larger gains at lower bitrates. The corresponding downstream evaluations improve average scores by 0.03--0.08.

\paragraph{Micro-expert granularity.} Figure \ref{fig:ablation_slices_num_c4_ppl} reports C4 PPL with 2, 4, and 8 micro-experts per expert. Finer granularity generally yields lower PPL, consistent with non-uniform neuron sensitivity within experts; on Qwen3-30B-A3B the three settings are essentially tied. We use 8 micro-experts per expert as the default for the best accuracy--efficiency trade-off.

\paragraph{Seed sensitivity stabilization.} TurboQuant's random rotation introduces seed-dependent variation. On DeepSeek-v1-MoE, where baseline fluctuation is pronounced, Table~\ref{tab:seed_stability} shows that IPE-TQ-DP reduces the C4 PPL range from 16.50--33.81 to 11.42--11.48 across 6 seeds by protecting the high-sensitivity units that drive seed-induced variation. More discussion is in Appendix \ref{app:seed_sensitivity}.


\subsection{Deployment Efficiency}
\label{subsec:deployment}

Our layer-wise process quantizes each layer independently and releases it immediately, allowing us to quantize a 30B MoE model like Qwen3-30B-A3B in approximately 2.5 hours on a single GPU. The resulting allocation is deployment-friendly: micro-experts of the same bitwidth are merged into dense blocks, and pruned units are dropped entirely. On this layout, we implement a prototype mixed-precision inference kernel in Triton that adds a bitwidth dimension to the parallelism hierarchy: bitwidth groups within an expert are scheduled in parallel, fused rotation groups are further parallelized, and static graph optimization improves performance. The implementation and acceleration design, together with measured inference speed on Qwen3-30B-A3B, are described in Appendix \ref{app:industrial_deployment}.

\section{Conclusion}
DartMoQP unifies mixed-precision quantization and structured pruning for MoE models: 0-bit is priced as a regular bitwidth in the quantizer's own loss space, and an exact dynamic program allocates the budget across micro-experts. The framework is robust to how this price is estimated, so the contribution stands on the unified search rather than on any particular estimator. The advantage is absolute at ultra-low bit widths: below 1.0 bpw, a budget without 0-bit candidates is structurally infeasible, so methods that never prune cannot follow. We hope future compression methods can build on this view of pruning as a continuous extension of quantization.


\bibliography{custom}

\begin{table*}[t]
\centering
\small
\setlength{\tabcolsep}{3pt}
\begin{tabular}{llcccccccccccc}
\toprule
Model & Method & Wiki $\downarrow$ & C4 $\downarrow$ & Avg. $\uparrow$ & ARC-C & ARC-E & PIQA & BoolQ & Wino & MNLI & Hella & MMLU \\
\midrule
DSv2 & GPTQ-Origin & 8.88 & 13.53 & 0.58 & 0.41 & 0.71 & 0.74 & 0.67 & 0.61 & 0.41 & 0.69 & 0.40 \\
DSv2 & TQ-Origin & 7.96 & 11.03 & 0.65 & 0.48 & 0.78 & 0.78 & 0.76 & 0.70 & 0.46 & 0.73 & 0.52 \\ 
DSv2 & CAMERA-GPTQ & 8.42 & 13.08 & 0.60 & 0.46 & 0.74 & 0.74 & 0.66 & 0.68 & 0.41 & 0.69 & 0.43 \\
DSv2 & CAMERA-TQ & 7.40 & 10.95 & 0.66 & 0.49 & 0.78 & 0.77 & 0.79 & \textbf{0.73} & 0.47 & 0.73 & 0.50 \\
DSv2 & GEMQ & 8.47 & 14.82 & 0.57 & 0.42 & 0.74 & 0.76 & 0.66 & 0.63 & 0.40 & 0.61 & 0.37 \\
DSv2 & CAMERA-TQ-DP & 7.35 & 11.27 & 0.67 & 0.50 & 0.79 & 0.77 & \textbf{0.80} & 0.71 & 0.50 & \textbf{0.74} & 0.50 \\
DSv2 & GPTQ-DP & 8.11 & 12.58 & 0.61 & 0.45 & 0.76 & 0.75 & 0.69 & 0.66 & 0.40 & 0.70 & 0.46 \\
DSv2 & IPE-TQ-DP & \textbf{6.78} & \textbf{10.69} & \textbf{0.67} & \textbf{0.52} & \textbf{0.81} & \textbf{0.78} & 0.78 & 0.69 & \textbf{0.51} & 0.73 & \textbf{0.52} \\
\midrule
Qwen3 & GPTQ-Origin & 13.05 & 19.99 & 0.56 & 0.37 & 0.61 & 0.71 & 0.74 & 0.63 & 0.45 & 0.63 & 0.29 \\
Qwen3 & TQ-Origin & 15.56 & 19.57 & 0.73 & 0.62 & 0.84 & 0.77 & 0.88 & 0.68 & 0.72 & 0.65 & 0.72 \\
Qwen3 & CAMERA-GPTQ & 11.69 & 18.58 & 0.55 & 0.39 & 0.63 & 0.73 & 0.68 & 0.67 & 0.39 & 0.67 & 0.28 \\
Qwen3 & CAMERA-TQ & 10.93 & 15.29 & 0.75 & 0.62 & 0.85 & 0.78 & 0.87 & 0.70 & 0.72 & 0.69 & 0.74 \\
Qwen3 & GEMQ & 9.50 & 14.04 & 0.72 & 0.61 & 0.84 & 0.79 & 0.85 & 0.70 & 0.56 & 0.71 & 0.66 \\
Qwen3 & CAMERA-TQ-DP & 10.28 & 14.75 & 0.75 & \textbf{0.66} & 0.86 & \textbf{0.80} & 0.88 & 0.70 & \textbf{0.79} & 0.54 & 0.74 \\
Qwen3 & GPTQ-DP & 9.83 & 14.80 & 0.64 & 0.47 & 0.73 & 0.74 & 0.82 & 0.68 & 0.58 & 0.68 & 0.39 \\
Qwen3 & IPE-TQ-DP & \textbf{9.27} & \textbf{13.60} & \textbf{0.76} & 0.64 & \textbf{0.86} & 0.79 & \textbf{0.88} & \textbf{0.70} & 0.70 & \textbf{0.74} & \textbf{0.76} \\
\midrule
DSv1 & GPTQ-Origin & 8.62 & 12.91 & 0.58 & 0.43 & 0.72 & 0.76 & 0.67 & 0.70 & 0.36 & 0.72 & 0.32 \\
DSv1 & TQ-Origin & 11.76 & 16.50 & 0.52 & 0.34 & 0.67 & 0.70 & 0.68 & 0.59 & 0.37 & 0.53 & 0.26 \\
DSv1 & CAMERA-GPTQ & 8.27 & 12.70 & 0.59 & 0.43 & 0.72 & 0.75 & 0.69 & 0.68 & 0.41 & 0.70 & 0.35 \\
DSv1 & CAMERA-TQ & 7.98 & 11.79 & 0.62 & 0.46 & 0.74 & 0.75 & \textbf{0.77} & 0.69 & \textbf{0.45} & 0.69 & 0.35 \\
DSv1 & GEMQ & 7.22 & 11.96 & 0.60 & 0.45 & 0.77 & 0.77 & 0.70 & 0.70 & 0.40 & 0.67 & 0.32 \\
DSv1 & CAMERA-TQ-DP & 7.80 & 11.86 & 0.62 & 0.46 & 0.75 & 0.76 & 0.76 & 0.71 & \textbf{0.45} & \textbf{0.73} & 0.36 \\
DSv1 & GPTQ-DP & 7.99 & 12.30 & 0.60 & 0.44 & 0.75 & 0.78 & 0.67 & 0.70 & 0.42 & \textbf{0.73} & 0.36 \\
DSv1 & IPE-TQ-DP & \textbf{7.21} & \textbf{11.30} & \textbf{0.63} & \textbf{0.48} & \textbf{0.78} & \textbf{0.78} & 0.75 & \textbf{0.71} & 0.43 & 0.72 & \textbf{0.37} \\
\midrule
Moon & GPTQ-Origin & 14.14 & 31.47 & 0.47 & 0.34 & 0.60 & 0.62 & 0.55 & 0.55 & 0.37 & 0.49 & 0.27 \\
Moon & TQ-Origin & 15.56 & 23.36 & 0.61 & 0.46 & 0.74 & 0.72 & 0.73 & 0.59 & 0.44 & 0.61 & 0.56 \\
Moon & CAMERA-GPTQ & 11.29 & 26.93 & 0.49 & 0.37 & 0.64 & 0.64 & 0.52 & 0.57 & 0.37 & 0.50 & 0.29 \\
Moon & CAMERA-TQ & 11.61 & 20.79 & 0.62 & 0.48 & 0.76 & 0.74 & \textbf{0.74} & 0.59 & 0.43 & 0.63 & \textbf{0.57} \\
Moon & GEMQ & 10.63 & 31.68 & 0.53 & 0.38 & 0.66 & 0.67 & 0.70 & 0.55 & 0.39 & 0.51 & 0.37 \\
Moon & CAMERA-TQ-DP & 10.36 & 20.76 & 0.61 & 0.47 & 0.75 & 0.73 & 0.73 & 0.59 & 0.43 & 0.63 & 0.53 \\
Moon & GPTQ-DP & 10.17 & 24.14 & 0.52 & 0.38 & 0.65 & 0.66 & 0.64 & 0.54 & 0.39 & 0.53 & 0.39 \\
Moon & IPE-TQ-DP & \textbf{8.02} & \textbf{16.59} & \textbf{0.62} & \textbf{0.51} & \textbf{0.78} & \textbf{0.74} & 0.68 & \textbf{0.62} & \textbf{0.44} & \textbf{0.65} & 0.53 \\
\midrule
OLMoE & GPTQ-Origin & 20.79 & 29.03 & 0.53 & 0.38 & 0.61 & 0.68 & 0.63 & 0.57 & 0.42 & 0.61 & 0.34 \\
OLMoE & TQ-Origin & 15.12 & 17.79 & \textbf{0.65} & 0.50 & \textbf{0.76} & \textbf{0.77} & \textbf{0.78} & 0.67 & \textbf{0.56} & \textbf{0.72} & 0.47 \\
OLMoE & CAMERA-GPTQ & 18.45 & 26.91 & 0.54 & 0.39 & 0.62 & 0.69 & 0.66 & 0.58 & 0.45 & 0.61 & 0.37 \\
OLMoE & CAMERA-TQ & 14.73 & 18.83 & 0.64 & 0.49 & 0.74 & 0.76 & 0.76 & \textbf{0.68} & 0.47 & \textbf{0.72} & \textbf{0.48} \\
OLMoE & GEMQ & \textbf{10.50} & 17.23 & 0.55 & 0.44 & 0.72 & 0.73 & 0.63 & 0.63 & 0.33 & 0.58 & 0.30 \\
OLMoE & CAMERA-TQ-DP & 17.28 & 22.75 & 0.61 & 0.47 & 0.73 & 0.72 & 0.75 & 0.65 & 0.50 & 0.68 & 0.41 \\
OLMoE & GPTQ-DP & 15.55 & 22.33 & 0.56 & 0.41 & 0.65 & 0.69 & 0.68 & 0.61 & 0.43 & 0.62 & 0.38 \\
OLMoE & IPE-TQ-DP & 12.20 & \textbf{17.19} & 0.63 & \textbf{0.50} & 0.75 & 0.76 & 0.74 & 0.67 & 0.52 & 0.70 & 0.45 \\
\bottomrule
\end{tabular}
\caption{Performance comparison of different methods on five MoE models at 2.0 bpw.}
\label{tab:results_2bpw}
\end{table*}

\clearpage
\appendix 
\section{Appendix}

\subsection{FP16 and Uniform 8-bit Baselines}
\label{app:uniform_8bit_baselines}

Table~\ref{tab:uniform_8bit_baselines} reports the FP16 and uniform 8-bit quantization baselines used to contextualize the main experimental results. The GPTQ-W8 and TurboQuant-W8 settings apply the two quantization backends used by DartMoQP, but do not use DartMoQP's expert reordering, slicing, mixed-precision allocation, pruning, or dynamic-programming search. Together with the original unquantized FP16 models, these results provide common reference points for evaluating the gains of the main method.

For GPTQ-W8 and TurboQuant-W8, all attention, shared-FFN, and routed-expert linear projections are quantized uniformly to 8 bits; embeddings, normalization layers, and the language-model head remain in FP16. Both quantizers use a group size of 128 and preserve the original MoE architecture and routing. Quantization is calibrated using 64 WikiText2 sequences of length 2048 with seed 42. TurboQuant uses layer-wise QR rotations with seed $42+l$, where $l$ denotes the layer index. Reported downstream results use five-shot evaluation. ARC-Challenge, ARC-Easy, PIQA, and HellaSwag report normalized accuracy; the remaining tasks report accuracy. \textit{Avg.} is the unweighted mean over the eight downstream tasks. Lower perplexity is better, whereas higher downstream accuracy is better.

\begin{table*}[t]
\centering
\small
\setlength{\tabcolsep}{3pt}
\begin{tabular}{llcccccccccccc}
\toprule
Model & Setting & Wiki & C4 & Avg. & ARC-C & ARC-E & PIQA & BoolQ & Wino & MNLI & Hella & MMLU \\
\midrule
DSv1 & FP16          & 6.51 & 9.04  & 0.68 & 0.52 & 0.80 & 0.81 & 0.78 & 0.75 & 0.50 & 0.79 & 0.45 \\
DSv1 & GPTQ-W8       & 6.51 & 9.05  & 0.67 & 0.53 & 0.80 & 0.80 & 0.78 & 0.75 & 0.50 & 0.79 & 0.45 \\
DSv1 & TurboQuant-W8 & 6.51 & 9.05  & 0.67 & 0.52 & 0.79 & 0.81 & 0.78 & 0.74 & 0.50 & 0.79 & 0.45 \\
\midrule
DSv2 & FP16          & 6.31 & 8.91  & 0.71 & 0.57 & 0.84 & 0.82 & 0.79 & 0.76 & 0.49 & 0.80 & 0.58 \\
DSv2 & GPTQ-W8       & 6.31 & 8.91  & 0.71 & 0.57 & 0.84 & 0.82 & 0.79 & 0.77 & 0.50 & 0.80 & 0.58 \\
DSv2 & TurboQuant-W8 & 6.31 & 8.91  & 0.70 & 0.57 & 0.84 & 0.82 & 0.79 & 0.76 & 0.50 & 0.80 & 0.58 \\
\midrule
Moon & FP16          & 7.12 & 10.36 & 0.74 & 0.63 & 0.86 & 0.82 & 0.82 & 0.75 & 0.52 & 0.81 & 0.70 \\
Moon & GPTQ-W8       & 7.12 & 10.36 & 0.74 & 0.64 & 0.86 & 0.82 & 0.82 & 0.75 & 0.52 & 0.81 & 0.70 \\
Moon & TurboQuant-W8 & 7.12 & 10.37 & 0.74 & 0.63 & 0.86 & 0.82 & 0.82 & 0.75 & 0.52 & 0.81 & 0.70 \\
\midrule
OLMoE & FP16          & 9.56 & 12.76 & 0.70 & 0.57 & 0.81 & 0.81 & 0.81 & 0.70 & 0.58 & 0.80 & 0.53 \\
OLMoE & GPTQ-W8       & 9.56 & 12.76 & 0.70 & 0.57 & 0.81 & 0.81 & 0.81 & 0.70 & 0.58 & 0.80 & 0.53 \\
OLMoE & TurboQuant-W8 & 9.57 & 12.77 & 0.70 & 0.57 & 0.81 & 0.81 & 0.81 & 0.69 & 0.58 & 0.80 & 0.53 \\
\midrule
Qwen3 & FP16          & 8.71 & 12.15 & 0.80 & 0.68 & 0.88 & 0.83 & 0.89 & 0.70 & 0.82 & 0.78 & 0.80 \\
Qwen3 & GPTQ-W8       & 8.72 & 12.16 & 0.80 & 0.68 & 0.88 & 0.83 & 0.89 & 0.70 & 0.82 & 0.78 & 0.80 \\
Qwen3 & TurboQuant-W8 & 8.73 & 12.17 & 0.80 & 0.68 & 0.88 & 0.83 & 0.89 & 0.70 & 0.82 & 0.78 & 0.79 \\
\bottomrule
\end{tabular}
\caption{FP16 and uniform 8-bit quantization baselines. Wino = Winogrande, Hella = HellaSwag.}
\label{tab:uniform_8bit_baselines}
\end{table*}

\subsection{Deployment Scheme and Prototype}
\label{app:industrial_deployment}

The standard mixed-precision search yields exact per-expert bit allocation over the structured micro-expert space, but deploying such highly personalized configurations in production inference frameworks raises two concerns. The first is structural: each expert requires its own quantization parameters, kernel dispatch path, and memory layout, which complicates batching, scheduling, and hardware utilization. The second is performance: bitwidth heterogeneity within and across experts slices the weight matrices into irregular fragments, so slower inference seems inevitable. We describe a simplified deployment scheme that retains nearly all accuracy benefits while reducing deployment complexity, report on a Triton-based prototype kernel that demonstrates its practical feasibility, and measure inference speed on Qwen3-30B-A3B.

Expert scheduling and coordination for efficient MoE inference have been studied at the systems level\cite{yu2026layerscope,yu2027pdscope}; the deployment scheme below is complementary, targeting the layout of mixed-bitwidth expert weights on a single GPU.

\subsubsection{Expert Merging and Memory Layout}

The key insight enabling efficient deployment is that the DP search already produces structurally regular allocations: within each expert, neurons are sorted by sensitivity and assigned non-increasing bitwidths, so high-bitwidth micro-experts are concentrated at the beginning of the weight matrix, low-bitwidth ones toward the end, and pruned (0-bit) neurons are simply dropped. This regularity makes expert merging straightforward and lossless.

The merging procedure groups micro-experts of the same bitwidth within an expert into a single contiguous matrix block. Since the allocation is already sorted and non-increasing, each bitwidth level occupies a single contiguous region of the weight matrix, requiring no reordering or padding. The resulting memory layout is deployment-friendly: each expert consists of a small number of dense blocks (one per active bitwidth level), with pruned units removed entirely. This operation has zero impact on quantization accuracy because it only reorganizes storage, not the bit allocation itself.

\subsubsection{Triton Kernel Implementation}

We have implemented a functionally complete prototype of the mixed-precision inference kernel based on Triton to demonstrate the deployability of this scheme. The end-to-end pipeline follows scheme retrieval, expert merging, quantization, and kernel execution.

Compared with conventional MoE inference, the mixed-precision kernel introduces a bitwidth dimension in the parallelism hierarchy, while experts themselves are processed serially as usual. We adopt a 3D parallelization strategy: different bitwidth groups within an expert are scheduled in parallel, rotation groups within each bitwidth level are further parallelized, and GEMM operations within each rotation group exploit fine-grained parallelism. This design maximizes hardware utilization under the mixed-bitwidth constraint, and the Triton programming model simplifies the implementation of this multi-level parallel structure. The current kernel is functionally complete but not yet fully optimized (particularly regarding load-balancing across bitwidth groups), and we leave more sophisticated scheduling strategies for future work.

One practical challenge arises from imbalanced bitwidth distribution within individual experts. When the number of neurons allocated to different bitwidths varies significantly, bit-level parallelism may suffer from load imbalance, leading to under-utilization of some computation lanes. This degradation is more pronounced in experts with highly skewed sensitivity distributions.

\subsubsection{Measured Inference Speed}

With the allocation merged into regular dense blocks, the remaining question is speed. Both batched inference and token-by-token decoding are memory-bandwidth-bound: generating a token requires one pass over the weights of the active experts and comparatively little computation, so speed is governed by bandwidth rather than compute. In this regime the quantized model holds a natural advantage: it reads only a fraction of the bytes of the unquantized model. What can erode this advantage is launch overhead: the kernel dispatches one task per bitwidth group of each active expert, so the number of launches per step scales with the product of the number of active experts and the number of bitwidth levels; each launch carries a fixed cost, and the finer the tasks, the larger the share of launch overhead in total time. Once the per-step launch overhead is amortized, the saved bandwidth translates directly into throughput, and the quantized model can in principle match the unquantized one. Methods for amortizing launches include batching multiple tokens or requests into a single launch and issuing independent tasks on parallel streams; scheduling bitwidth groups in parallel, as the prototype does, is one such method. The fusion and static graph optimizations already present in the prototype then take full effect.

Token-by-token decoding is where launch overhead is most acute: at batch size 1 there is no batch dimension to amortize over, and the launch cost of hundreds of small tasks per step falls entirely on a single token. Here the kernel structure itself does the amortization: same-bitwidth tasks are absorbed into a few launches per step, so that decode speed does not hinge on batch size; scheduling, as noted above, still leaves room for improvement.

In practice, the 1 bpw and 2 bpw Qwen3-30B-A3B models produced by the 2.5-hour layer-wise quantization described in the main text run end to end with the prototype kernel on a single 32GB consumer GPU. At batch size 1, their best generation speeds are 14.2 and 13.2 tokens/s, respectively 86\% and 80\% of a uniformly FP8-quantized 30B model (16.5 tokens/s) on the same GPU. The full inference code, including Triton kernel implementations and the expert-merging dispatcher, is provided in the supplementary materials for reproducibility.

\subsection{Log-Domain Quadratic Law and 0-Bit Extrapolation}
\label{app:quadratic_law}

We compute per-neuron proxy quantization loss at 1--4 bits using the sensitivity metric matched to each quantizer, and examine its dependence on bitwidth in the logarithmic domain. A consistent empirical pattern emerges:
\begin{equation}
    \log L_i(b) = p_i b^2 + q_i b + r_i,
\end{equation}
where $L_i(b)$ is the loss of the $i$-th neuron or micro-expert at bitwidth $b$, and $p_i, q_i, r_i$ are fitting parameters.

Figure \ref{fig:log_quadratic_fit_a} shows representative curves for a DeepSeek-v2-Lite expert: both shallow and deep layers are well fit by a quadratic function, with different neurons exhibiting consistent shapes but shifted vertically according to their sensitivity. The pattern holds across GPTQ and TurboQuant backends, across neurons with widely varying sensitivity within the same expert, and across both shallow and deep network layers.

\begin{figure*}[htbp]
\centering
\includegraphics[width=1\textwidth]{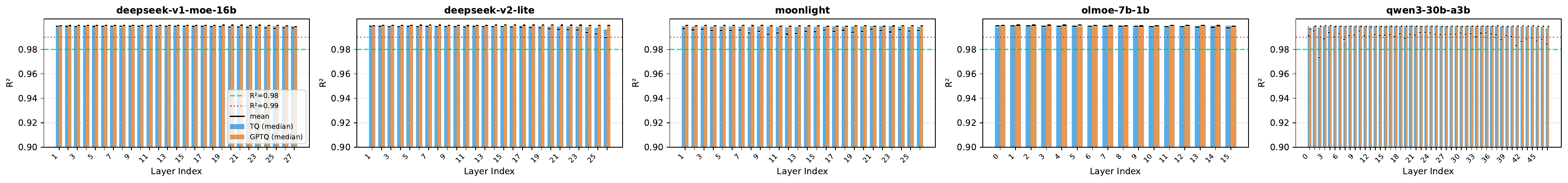}
\caption{Comparison of log-domain quadratic fitting goodness-of-fit $R^2$ on different models and network layers}
\label{fig:log_r2_comparison}
\end{figure*}

Figure \ref{fig:log_r2_comparison} summarizes the fitting goodness across all evaluated models and layers, with median $R^2$ values near 0.99, showing that the quadratic fit is not an isolated observation but a stable statistical regularity.

The practical value of this empirical law is that it enables direct extrapolation of 0-bit (pruning) loss as
\begin{equation}
    \hat{L}_i(0)=\exp(r_i),
\end{equation}
placing pruning loss in the same loss space as 1--4 bit quantization and eliminating the need for manual pruning penalty coefficients.

\subsubsection{Rate-Distortion Theoretic Motivation}

The log-domain quadratic fit is an \textit{empirical high-precision approximation} valid in the practical bitwidth range (roughly $b\in[1,6]$), not a mathematically exact theorem. Below we provide a rate-distortion-theoretic motivation for why such a form emerges naturally.

\paragraph{High-bit regime.}
In the high-resolution limit, the Panter-Dite formula gives the distortion of a source with density $f(x)$ under $b$-bit scalar quantization as
\[
D(b) \approx \frac{1}{12} \left( \int |f(x)|^{1/3} dx \right)^3 \cdot 4^{-b},
\]
so $\log D(b) = \log C - 2b \log 2$, a linear function of $b$, corresponding to a quadratic coefficient $p=0$.

\paragraph{Low-bit regime.}
At low bitrates the high-resolution approximation breaks down, introducing correction terms:
\[
D(b) = C_0 \cdot 4^{-b} \cdot \left(1 + C_1 \cdot 2^{-b} + C_2 \cdot 4^{-b} + o(4^{-b})\right).
\]
Taking logarithms and expanding $\log(1+x) \approx x - x^2/2$ introduces terms in $2^{-b}$ and $4^{-b}$. Over the limited interval $b\in[1,6]$, this smooth function can be approximated by a quadratic polynomial $pb^2+qb+r$ with extremely high precision.

\subsubsection{Robustness of 0-Bit Extrapolation}
\label{app:robust_extrapolation}

The log-domain quadratic fit holds for the vast majority of neurons with $R^2 > 0.99$, forming the empirical foundation of our unified quantization-pruning framework. Nevertheless, extrapolation to $b=0$ is not guaranteed to be accurate for every individual unit, and a subset of neurons exhibit non-smooth behavior in the 1--2 bit regime that can make $\hat{L}_i(0)=\exp(r_i)$ unreliable.

Our position on this issue is pragmatic and three-fold. First, we quantify the problem: violations are rare overall, strongly concentrated in low-sensitivity and rarely-activated units, and modest in severity where they occur. Second, we apply a simple conservative safeguard (a clipping rule with $\alpha=2.0$) that prevents any single unit from grossly overestimating the benefit of pruning. Third, we argue that the global DP search is inherently robust to these small perturbations, because allocation decisions depend on relative marginal gains across thousands of micro-experts rather than precise values for any single unit. The subsections below substantiate each of these claims with empirical data, and we also flag the Qwen3-30B outlier as an interesting direction for future investigation.

\paragraph{Prevalence of unreliable extrapolations.}
We flag an extrapolation as unreliable when $\hat{L}_i(0) < L_i(1)$, meaning the extrapolated 0-bit loss falls below the measured 1-bit loss, which would overestimate the benefit of pruning.

The prevalence depends strongly on the quantization backend. Under TurboQuant, the fraction of unreliable neurons ranges from 0.24\% to 4.09\% across the five evaluated models, with a median of 1.3\%. Under GPTQ, violations are negligible: less than 0.01\% across all models, and in some cases fewer than ten neurons in total. This gap is consistent with the intuition that GPTQ's Hessian-aware optimization produces smoother loss curves, while TurboQuant's random rotation injects additional noise that can distort fits for near-flat neurons.

The vast majority of unreliable extrapolations are concentrated in low-sensitivity units. For example, in Moonlight-16B under TurboQuant, the violation rate decreases monotonically from 5.52\% in the lowest sensitivity decile to 1.03\% in the highest, a roughly five-fold difference. This pattern is consistent with low-sensitivity neurons (whose loss curves are nearly flat in the 1--4 bit range) being most susceptible to extrapolation error.

A second, even stronger, axis of concentration is expert activation frequency, or \textit{expert hotness}. Intuitively, experts that are rarely activated accumulate less gradient signal during training and tend to have flatter, noisier loss curves, making them more prone to extrapolation failure. Table~\ref{tab:extrap_violation_expert_act} breaks down violation rates by expert activation quintile (Q1 = coldest, Q5 = hottest) for all five models under TurboQuant. The gap is substantially larger than the sensitivity-decile gap: for Qwen3-30B-A3B, the coldest quintile has a 16.6\% violation rate versus 0.5\% for the hottest, a 33$\times$ difference. Moonlight and OLMoE show similar patterns with 7$\times$ and 12$\times$ gaps, respectively. Since cold experts also tend to have lower overall sensitivity, this finding reinforces the same underlying mechanism from a different angle.

\begin{table}[t]
  \centering
  \small
  \begin{tabular}{lccccc}
    \toprule
    Model & Q1 (cold) & Q2 & Q3 & Q4 & Q5 (hot) \\
    & \multicolumn{5}{c}{violation rate (\%)} \\
    \midrule
    DSv1 & 0.484 & 0.323 & 0.369 & 0.279 & 0.195 \\
    DSv2 & 1.706 & 1.469 & 1.416 & 1.162 & 0.827 \\
    Moon & 7.110 & 2.522 & 2.413 & 1.340 & 0.959 \\
    OLMoE & 0.746 & 0.274 & 0.093 & 0.076 & 0.064 \\
    Qwen3 & 16.639 & 4.453 & 1.593 & 0.961 & 0.509 \\
    \bottomrule
  \end{tabular}
  \caption{Violation rate by expert activation quintile (TurboQuant). Q1 = coldest experts (lowest activation rate), Q5 = hottest. \textit{Note:} Experts are ranked by activation rate per layer and grouped into quintiles; rates are pooled over valid neurons within each quintile, and zero-activation experts yield no valid fit and are excluded, so the five columns do not average to the model-level rate.}
  \label{tab:extrap_violation_expert_act}
\end{table}

The severity of violations is also modest for most models: the median ratio $\hat{L}_i(0) / L_i(1)$ among unreliable units ranges from 0.81 to 0.87 across four of the five models, meaning the extrapolation underestimates pruning loss by 13--19\% on average. Qwen3-30B-A3B is an outlier, with a median ratio of 0.63 and the highest overall violation rate (4.09\%), suggesting that larger or deeper models may exhibit more complex distortion-rate behavior in the low-bit regime. We return to this point below.

\paragraph{Causes.}
Two factors contribute to unreliable extrapolations. First, low-sensitivity neurons with nearly flat loss curves in the 1--4 bit range are susceptible: small measurement noise can distort the quadratic fit near the $b=0$ boundary. Second, neurons with bimodal or heavy-tailed activation patterns may have genuinely non-smooth distortion-rate behavior that the quadratic model cannot capture. The strong concentration of violations in low-sensitivity deciles supports the first factor as the dominant cause.

The pattern also varies substantially across layers within a single model. Table~\ref{tab:extrap_violation_by_stage} reports per-stage violation rates for all five models under TurboQuant, where stages are defined by equally partitioning layers by index into early (first third), middle (middle third), and late (remaining layers). Two patterns stand out. First, the full-layer range can be very wide (from 0.04\% to 10.59\% in the extreme case of Qwen3-30B-A3B), indicating that depth and layer-specific activation statistics play a non-trivial role. Second, the \textit{shape} of the depth profile differs across architectures: the two DeepSeek models and OLMoE show a pronounced late-stage increase, while Moonlight is fairly flat across stages, and Qwen3-30B is high throughout with a late peak. This architectural variability suggests that layer depth alone is not the driver; rather, it interacts with each model's specific training dynamics and activation statistics.

\begin{table}[t]
  \centering
  \small
  \begin{tabular}{lcccc}
    \toprule
    Model & Early & Middle & Late & Full-layer range \\
    & \multicolumn{3}{c}{violation rate (\%)} & \\
    \midrule
    DSv1 & 0.15 & 0.11 & 0.73 & 0.04--1.54 \\
    DSv2 & 0.19 & 0.25 & 3.37 & 0.11--9.22 \\
    Moon & 2.45 & 3.26 & 2.62 & 1.40--4.51 \\
    OLMoE & 0.13 & 0.09 & 0.47 & 0.05--0.87 \\
    Qwen3 & 3.97 & 3.10 & 5.21 & 2.20--10.59 \\
    \bottomrule
  \end{tabular}
  \caption{Violation rate by model stage (TurboQuant). Stages are obtained by equally dividing layers by index into early (first $n{/}3$), middle (next $n{/}3$), and late (remaining).}
  \label{tab:extrap_violation_by_stage}
\end{table}

\paragraph{Safeguard.}
As a guard against unreliable extrapolations, we apply a simple clip: if $\hat{L}_i(0) < L_i(1)$, we set $\hat{L}_i(0) = L_i(1) \cdot \alpha$, where $\alpha = 2.0$ is a conservative safety margin. This ensures pruning is never artificially cheaper than 1-bit quantization by more than a factor of two; since the affected units are predominantly low-sensitivity, the exact value of $\alpha$ has negligible impact on the final allocation. The safeguard affects approximately 0.2--4.1\% of neurons under TurboQuant (matching the violation rates above) and effectively zero under GPTQ.

Since unreliable extrapolations are rare and predominantly affect low-sensitivity units, the global DP search naturally absorbs these small perturbations: allocation decisions depend on relative marginal gains across thousands of micro-experts, not precise values for any single unit.

\paragraph{Validation against direct zeroing loss.}
We further validate the extrapolated 0-bit loss against directly measured local zeroing loss. For each micro-expert, $L_{0,i}^{\mathrm{direct}}$ is obtained by zeroing the unit while keeping all other weights fixed, and $\hat L_{0,i}^{\mathrm{fit}}$ is the log-quadratic extrapolation from measured 1--4 bit losses.

The two scores are highly consistent in both distribution and ranking. The mean Spearman rank correlation across models and layers is $0.966$:
\[
\rho_{\mathrm{S}}
=
\operatorname{corr}
\left(
\operatorname{rank}\!\left(\hat L_{0}^{\mathrm{fit}}\right),
\operatorname{rank}\!\left(L_{0}^{\mathrm{direct}}\right)
\right).
\]
Defining the log residual as
\[
r_i
=
\log \hat L_{0,i}^{\mathrm{fit}}
-
\log L_{0,i}^{\mathrm{direct}},
\]
and the robust MAD-normalized deviation
\[
z_i^{\mathrm{MAD}}
=
\frac{
\left|r_i-\operatorname{median}(r)\right|
}{
\sigma_{\mathrm{MAD}}
},
\]
where $\sigma_{\mathrm{MAD}} = 1.4826\cdot\operatorname{MAD}(r)$ and the factor $1.4826$ calibrates the MAD to the standard deviation of a Gaussian distribution. Only $4.06\%$ of units exceed the MAD outlier threshold of three. Thus the extrapolated score preserves the relative unit importance reflected by direct local zeroing loss.

Despite this strong rank consistency, the extrapolated score is systematically larger than the direct score:
\[
\operatorname{median}_{i\in l}
\left(
\frac{
\hat L_{0,i}^{\mathrm{fit}}
-
L_{0,i}^{\mathrm{direct}}
}{
L_{0,i}^{\mathrm{direct}}
}
\right)
\in [61.3\%,\,63.3\%],
\]
and more than $99.7\%$ of units satisfy $\hat L_{0,i}^{\mathrm{fit}} > L_{0,i}^{\mathrm{direct}}$. Therefore, extrapolation should not be interpreted as an unbiased estimate of isolated zeroing loss; it provides a rank-consistent but more conservative 0-bit pruning penalty for global bit allocation.

This conservative penalty shifts the pruning--precision trade-off. We define the fraction of retained micro-experts (coverage) as
\[
\operatorname{coverage}
=
\frac{
\#\{i:b_i>0\}
}{
\#\{i\}
},
\]
where $b_i$ is the bitwidth assigned to the $i$-th micro-expert, and the average bitwidth of retained units as
\[
\operatorname{mean\ surviving\ bits}
=
\frac{
\sum_i b_i
}{
\#\{i:b_i>0\}
}.
\]
Under the same total bit budget, extrapolation increases coverage while reducing the average bitwidth of retained units. On DeepSeek-v2-Lite at 1.50 bpw, for example, switching from Direct to Extrapolate increases coverage from $0.582$ to $0.736$, while reducing the average precision of retained units from $2.772$ to $2.146$ bits. Thus Direct favors aggressive pruning with concentrated precision, whereas Extrapolate retains more FFN hidden-channel directions at lower precision.

End to end, however, the two sources are near equivalent. Direct leads at the lowest bitrates, where aggressive pruning concentrates the scarce budget on the most sensitive units; at 1.0 bpw on DeepSeek-v2-Lite the gap is still about 4\% in Direct's favor ($18.20$ vs.\ $18.96$ C4 PPL), while at 1.5 and 2.0 bpw the two are within half a percent ($13.07$ vs.\ $13.00$ and $10.92$ vs.\ $10.87$). Across the five evaluated models, neither source is uniformly ahead. The choice between them is therefore an implementation option rather than a performance claim: we default to extrapolation because it reuses the measured 1--4 bit losses with no additional forward passes, and direct zeroing is available as a drop-in alternative.

The complete grid, with five candidate 0-bit losses (the extrapolated fit, direct zeroing, no 0-bit option, magnitude, activation), five models, and target bitrates from 0.5 to 2.0 bpw with Wiki/C4 PPL per cell, is given in Table~\ref{tab:e1_zero_bit_source} (Section~\ref{subsec:ablation}). The two loss-space tracks stay close end to end despite a ${\sim}60\%$ level difference in their 0-bit prices, because the search draws on rank consistency and order of magnitude rather than exact levels.

\paragraph{Further discussion on the Qwen3-30B outlier.}
Qwen3-30B-A3B exhibits both the highest violation rate and the most severe underestimation among the five models. While this could be due to its larger size (30B parameters vs. 7--16B for the others), it may also reflect architectural differences such as wider experts, different activation functions, or different depth-wise sensitivity distributions. A more systematic investigation (varying model size while controlling architecture, or examining per-layer patterns across model scales) would be needed to disentangle these factors. We leave this as an interesting direction for future work.

\subsection{Sensitivity Metrics for Different Quantizers}
\label{app:loss_function}

Different quantizers have different error characteristics in MoE low-bit compression, and no single sensitivity metric works equally well across all of them. DartMoQP uses a unified search framework but matches different sensitivity metrics to different quantizer backends.

\subsubsection{Why Per-Element MSE Fails for Rotating Quantizers}

\begin{figure*}[htbp]
\centering
\includegraphics[width=0.96\textwidth]{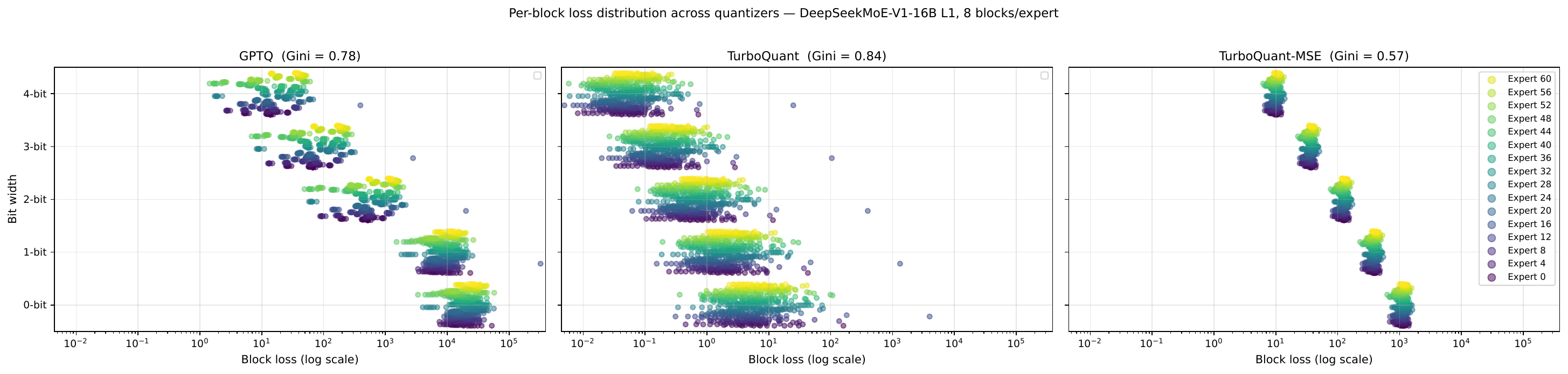}
\caption{Comparison of micro-expert-level quantization loss for layer 1 of DeepSeek-v1-MoE-16B under different quantizers and loss metrics}
\label{fig:quant_compare_dsv1}
\end{figure*}

TurboQuant's random orthogonal matrix transformation introduces geometric isotropization: random orthogonal transforms approximate Haar measure properties, flattening the energy distribution of neuron weight vectors across dimensions and making them nearly isotropic in the new basis. After rotation, weight component errors become statistically identical across neurons, so traditional per-element weight MSE loses its ability to distinguish neuron importance, and the static numerical reconstruction error it measures no longer correlates with actual model output impact. As shown in Figure~\ref{fig:quant_compare_dsv1}~(c), TurboQuant evaluated with per-element MSE yields highly convergent losses and nearly uniform allocation, leaving no room for mixed-precision optimization.

\subsubsection{Input Manifold-Aware Loss}

To address this issue, we need a loss metric that measures the impact of quantization errors on actual model outputs rather than just static weight reconstruction. The core insight is that neurons activated more frequently by inputs or contributing more to outputs will have larger quantization losses; this principle holds even after rotation, because the input manifold preserves the relative importance of neurons.

For a linear projection in an FFN, the local output error takes the form
\begin{equation}
\begin{aligned}
\mathcal{L}_{\mathrm{out}}
&= \frac{1}{n}\|XW-X\hat{W}\|_F^2 \\
&= \operatorname{tr}\left((W-\hat{W})^\top C_X (W-\hat{W})\right),
\end{aligned}
\label{eq:loss_output_1}
\end{equation}
where $C_X=\frac{1}{n}X^\top X$ is the empirical second-moment matrix (uncentered covariance) of the calibration set input. This formula shows that the impact of weight quantization error on the output is weighted by the input distribution.

The two quantizers we support both fall under this input-manifold-aware framework, differing only in the specific loss functional form:

\paragraph{TurboQuant (L1 inner-product loss).}
For the rotating quantizer, we define the sensitivity metric as the expected absolute inner product error:
\begin{equation}
\mathcal{L}_{\mathrm{TQ}}(w_i,\hat{w}_i^b)
=
\mathbb{E}_{x\sim\mathcal{D}_{\mathrm{calib}}}
\left[
\left|x^\top e_i^b\right|
\right],
\label{eq:tq_loss_appendix}
\end{equation}
where $e_i^b=w_i-\hat{w}_i^b$ is the quantization error of the $i$-th neuron at bitwidth $b$. This loss directly measures the projection magnitude of the quantization error onto the calibration input directions.

\paragraph{GPTQ (L2 Hessian-aware loss).}
For non-rotating per-row quantizers like GPTQ, the quantization process already uses calibration input to estimate Hessian information. We therefore directly use the Hessian-aware loss as the sensitivity source:
\begin{equation}
\mathcal{L}_{\mathrm{GPTQ}}(w_i,\hat{w}_i^b)
=
\mathbb{E}_{x\sim\mathcal{D}_{\mathrm{calib}}}
\left[
\left(x^\top e_i^b\right)^2
\right]
=
(e_i^b)^\top C_X e_i^b,
\label{eq:gptq_loss}
\end{equation}
which is consistent with the local output error in Equation~\ref{eq:loss_output_1}.

Both metrics express the same underlying idea (weighting quantization error by its impact on forward outputs through the input distribution), and both feed into the same global DP search. Figures~\ref{fig:quant_compare_dsv1}~(a) and~(b) verify the effectiveness of this approach for TurboQuant and GPTQ respectively, showing significant sensitivity heterogeneity that provides clear optimization space for mixed-precision allocation. In this way, DartMoQP does not rely on a specific quantizer but provides a unified mixed-precision search interface for different backends.

\subsection{Micro-Expert Granularity and Budget Transfer}
\label{app:block_convergence}

\begin{figure*}[t]
\centering
\includegraphics[width=0.96\textwidth]{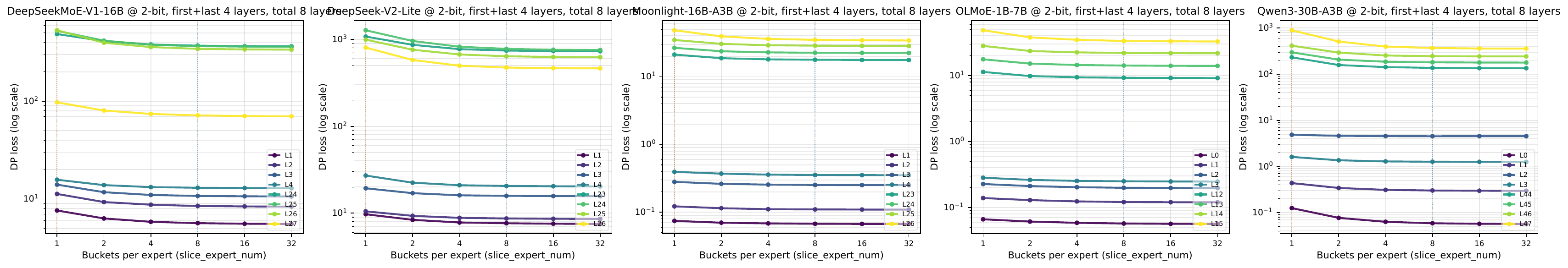}
\caption{Layer-wise DP search loss as a function of the number of micro-experts per expert ($S$), shown for the first and last layers of DeepSeek-v2-Lite under TurboQuant (L1 inner-product loss). Gains saturate as $S$ increases: moderate slicing already captures most of the available headroom.}
\label{fig:headroom1}
\end{figure*}

For mainstream MoE models and quantization algorithms, increasing slicing granularity reduces layer-wise DP search loss under continuous micro-expert constraints, with gains saturating at fine granularities (Figure~\ref{fig:headroom1}). The underlying mechanism is bitwidth budget transfer: because neurons differ widely in quantization sensitivity, reducing bitwidth on low-sensitivity units costs little, while increasing bitwidth on high-sensitivity units gains much; finer granularity allows the DP search to match bitwidth to marginal gain more precisely, lowering total loss at the same average bitwidth until the gains converge.

From a complexity standpoint, the globally optimal unconstrained allocation over $N$ neurons is infeasible to enumerate directly. The continuous micro-expert constraint (sorting neurons within each expert by sensitivity and then allocating bitwidths in non-increasing order across consecutive blocks) strikes a pragmatic balance. Strict optimality of sorted allocations requires that sensitivity rankings be consistent across all bitwidths, which rarely holds exactly; but sorting by 2-bit loss yields approximate consistency with only minor local crossovers, so the empirical cost of the constraint is small, while the constraint itself restricts the feasible set to monotone allocations that support the deployment scheme in Appendix~\ref{app:industrial_deployment}.

Dynamic programming is necessary within this structured space because marginal gains vary non-uniformly across bitwidth levels. A single sensitivity ranking cannot capture which units benefit most from low-bit versus high-bit increases, whereas DP compares all combinations to find the optimal transfer of budget from low- to high-marginal-gain units.

\subsubsection{Budget Transfer Mechanism: An Intuitive Verification}
\label{app:budget_transfer}

\begin{figure*}[htbp]
\centering
\includegraphics[width=0.98\textwidth]{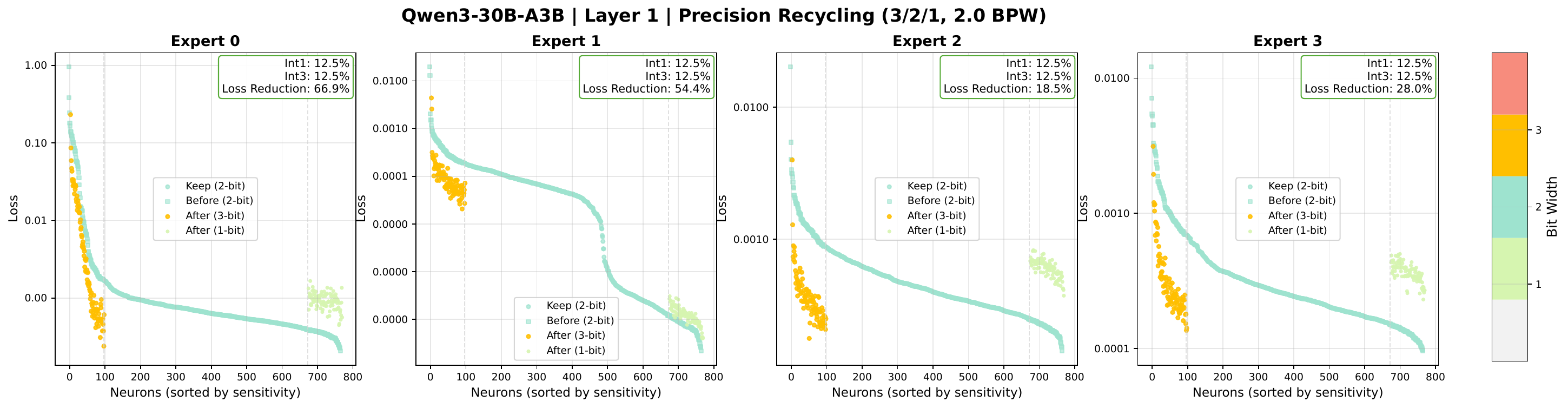}
\caption{Budget transfer illustration on four experts from the first layer of Qwen3-30B-A3B (TurboQuant, L1 inner-product loss). Neurons are sorted by descending sensitivity. Starting from a uniform 2-bit baseline (cyan curve), promoting the top 12.5\% most sensitive neurons to 3 bits (orange) and demoting the bottom 12.5\% to 1 bit (green) reduces total loss while keeping the average bitwidth unchanged.}
\label{fig:budget_transfer_qwen3}
\end{figure*}

Figure~\ref{fig:budget_transfer_qwen3} provides a direct visualization of the budget transfer mechanism on four experts from the first layer of Qwen3-30B-A3B. Neurons are sorted along the horizontal axis in descending order of sensitivity, with the cyan curve marking the uniform 2-bit baseline at an average of 2.0~bpw. Starting from this baseline, we transfer bitwidth budget while keeping the global average fixed: the top 12.5\% most sensitive neurons are promoted to 3 bits (orange scatter points), the bottom 12.5\% least sensitive neurons are demoted to 1 bit (light green scatter points), and the middle 75\% remain at 2 bits.

The result matches the asymmetric gain pattern predicted above: high-sensitivity neurons see large loss reductions when upgraded, while low-sensitivity neurons incur only modest loss increases when downgraded, so the net effect across all four experts is a total loss reduction ranging from 18.5\% to 66.9\%, despite no change in average bitwidth. The following section presents the dynamic programming algorithm that implements this budget transfer principle at scale under structured micro-expert constraints.

\subsection{Quantizer-Agnostic Global Dynamic Programming Search}
\label{app:dynamic_programming_search}

Building on the continuous micro-expert framework established in the previous section, we now describe the dynamic programming search algorithm that finds the optimal mixed-precision allocation within this structured space. Direct enumeration of the full allocation space grows as $K^T$ where $T$ is the total number of micro-experts and $K$ the number of candidate bitwidths, which is exponential and completely infeasible at scale. The dynamic program solves this multiple-choice knapsack in time polynomial in $T$, $K$, and the budget $W$, avoiding the exponential enumeration; the sorted, non-increasing constraint derived above further restricts the feasible set to monotone allocations (serving deployment regularity rather than tractability), while incurring only negligible empirical cost.

\subsubsection{Dynamic Programming Search Algorithm}

The algorithm proceeds in two phases: preprocessing and DP search.

In preprocessing, neurons within each expert are sorted in descending order of sensitivity and divided into fixed-size micro-experts. All micro-experts are then ranked globally by a combined importance score (sensitivity multiplied by expert activation rate), so that units with the greatest impact on model output are prioritized for bit allocation. This global ordering enables a deployment-friendly structured search: bitwidths are constrained to be non-increasing along the sorted order, which means within each expert the highest-sensitivity neurons receive the most bits and the lowest-sensitivity neurons receive the fewest (or zero).

The DP state is defined as
\begin{equation}
dp[i][w][b_{\mathrm{prev}}]
=
\min_{\mathrm{scheme}}
\sum_{k=1}^{i}\mathrm{block\_loss}[k][b_k],
\label{eq:app_dp_state}
\end{equation}
where $i$ indexes the micro-experts processed so far, $w$ is the consumed
\emph{raw-weight} bit budget, $b_{\mathrm{prev}}$ is the bitwidth assigned
to the $i$-th micro-expert, and $\mathrm{block\_loss}[k][b_k]$ is the
manifold-aware loss when the $k$-th micro-expert uses $b_k$ bits. All
micro-experts within a layer have the same number of hidden channels;
therefore, after normalizing the raw-weight budget by the number of weights
per micro-expert, assigning $b$ bits to one micro-expert incurs a normalized
cost of $b$.

The state transition is
\begin{equation}
\begin{multlined}
dp[i+1][w+b][b]
=
\min\bigl(
dp[i+1][w+b][b], \\
dp[i][w][b_{\mathrm{prev}}]
+
\mathrm{block\_loss}[i+1][b]
\bigr),
\end{multlined}
\label{eq:app_dp_transition}
\end{equation}
subject to $b\leq b_{\mathrm{prev}}$, which enforces the non-increasing
allocation constraint. The optimal scheme is recovered by backtracking from
the state with minimum loss at the target raw-weight budget.

The DP optimizes the raw-weight budget used to define the reported target
bpw. Quantization metadata, including scales, zero points, and norms, is
accounted for separately when reporting effective storage cost. Because a
pruned micro-expert has neither quantized weights nor associated metadata,
pruning reduces both components of storage.

The overall time complexity is $O(TWK^2)$, where $T$ is the total number of
micro-experts, $W$ is the normalized target raw-weight budget, and $K$ is
the number of candidate bitwidths.

\paragraph{Design rationale.}
The non-increasing allocation constraint serves two purposes. First, it produces structurally regular allocations that simplify deployment: within each expert, bitwidths decrease monotonically along the sorted neuron order, matching the micro-expert tiling pattern expected by efficient inference kernels. Second, it prunes the search space from an unconstrained knapsack to a structured problem. The empirical cost of this constraint is small, as discussed in the previous section: sorting by sensitivity yields approximately optimal allocations with only minor local crossovers.

\paragraph{Micro-expert vs.\ per-neuron allocation.}
A natural question is why the DP operates on micro-experts rather than individual neurons. In principle, per-neuron DP is also polynomial ($O(NWK^2)$, where $N$ is the total number of neurons) and permits finer-grained allocation. In practice, micro-expert aggregation provides an effective balance between search cost and allocation accuracy.

First, \emph{computational and memory cost}: a typical MoE layer contains thousands of hidden channels distributed across dozens of experts. The state count of per-neuron DP grows linearly with the number of hidden channels, making layer-wise search slow and memory-intensive. After sorting neurons by sensitivity within each expert, we partition each expert into $S$ contiguous micro-experts, where $S\in\{2,4,8\}$ denotes the number of micro-experts per-expert and $S=8$ is the default. For an expert with hidden dimension $d_{\mathrm{ff}}$, each micro-expert contains $d_{\mathrm{ff}}/S$ hidden channels. Relative to per-neuron allocation, this reduces the number of allocation units, and hence the DP state count, by approximately a factor of $d_{\mathrm{ff}}/S$.

Second, \emph{accuracy--efficiency trade-off}: because neurons are sorted by sensitivity before partitioning, neurons within the same contiguous micro-expert have similar importance. Consequently, requiring them to share one bitwidth incurs little empirical loss of optimization headroom. The ablation in Section~\ref{subsec:ablation} (Figure~\ref{fig:ablation_slices_num_c4_ppl}) shows diminishing returns as $S$ increases from 2 to 4 and then to 8. With the default $S=8$, each micro-expert contains $d_{\mathrm{ff}}/8$ hidden channels while retaining most of the observed accuracy benefit. Thus, micro-expert partitioning preserves the main benefit of fine-grained allocation at a substantially lower search cost.

\paragraph{Energy-based CAMERA-TQ-DP baseline.}
CAMERA-TQ-DP is the controlled baseline reported in the main experiments. CAMERA itself contributes only the neuron-energy importance criterion, originally demonstrated at 2 bpw, and performs no bitwidth allocation; the global DP search, the micro-expert regrouping, and the 0-bit candidates are DartMoQP's, which is what allows the same criterion to be evaluated across the full 0.5--3.0 bpw range. It runs on the TurboQuant backend and replaces the quantization-loss-based sensitivity with CAMERA's neuron-energy metric. Neurons are sorted by descending energy, and the block loss for the $k$-th micro-expert at bitwidth $b$ is defined as
\[
\mathrm{block\_loss}_{\mathrm{energy}}[k][b]
=
\frac{\mathrm{total\_energy}[k]}{b+1},
\]
where $\mathrm{total\_energy}[k]$ is the sum of the CAMERA energy scores of the neurons in the micro-expert. The $+1$ in the denominator avoids division by zero at $b=0$ (pruning) and sets the 0-bit loss equal to the total energy, giving the DP a simple pruning penalty proportional to unit importance.

\subsubsection{Allocation Morphology}
\label{app:allocation_morphology}

\begin{figure*}[htbp]
\centering
\includegraphics[width=0.96\textwidth]{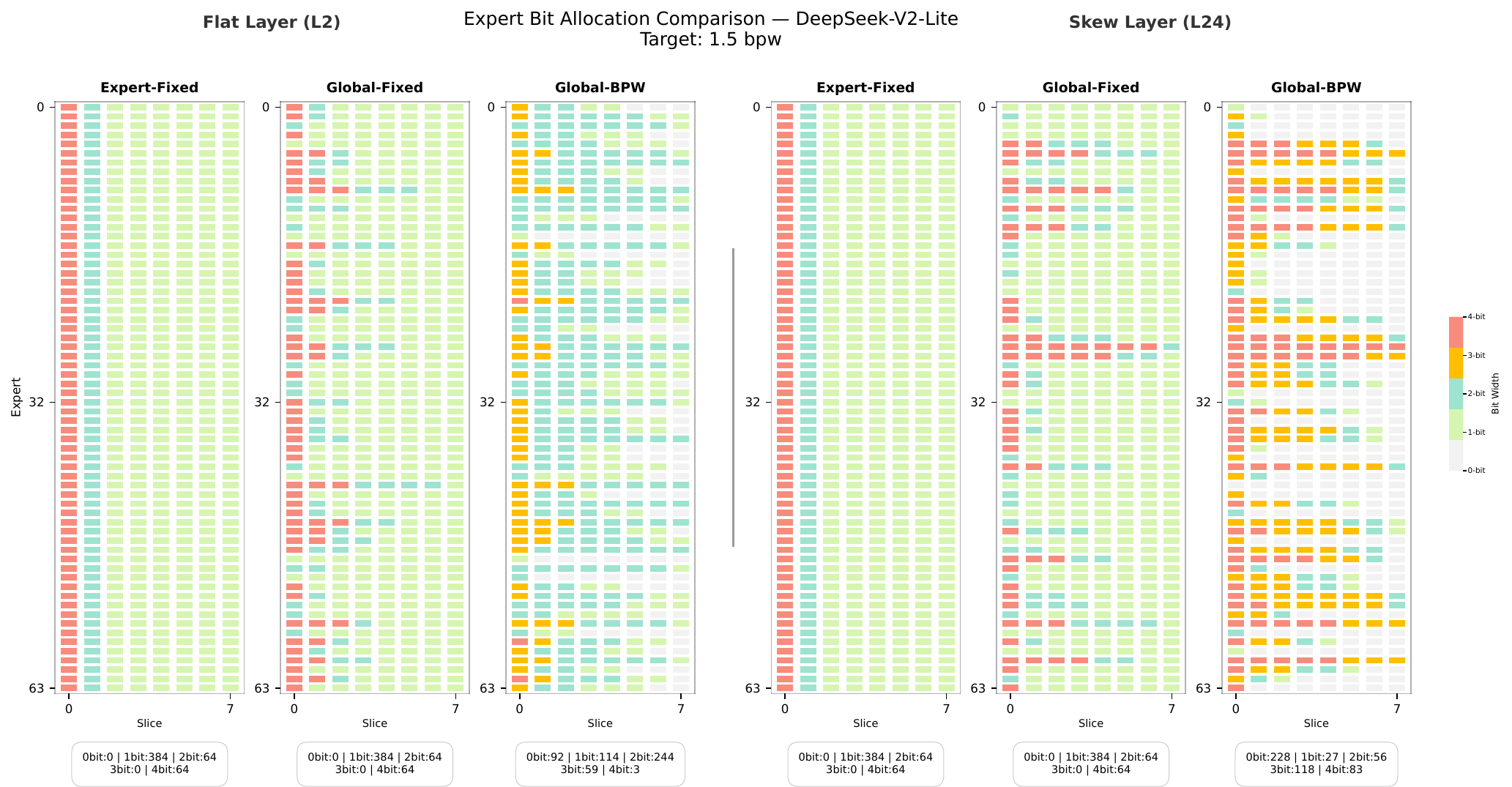}
\caption{Bit allocation morphology on an L2 expert of DeepSeek-v2-Lite under TurboQuant (2.0 bpw). Uniform allocation assigns the same bitwidth to every micro-expert (top, flat). DartMoQP's DP search concentrates higher bitwidths on high-sensitivity micro-experts and prunes low-sensitivity ones entirely (bottom, skewed), producing the characteristic non-increasing profile.}
\label{fig:allocation_compare}
\end{figure*}

Figure~\ref{fig:allocation_compare} contrasts uniform allocation with the skewed allocation produced by DartMoQP on an L2 expert of DeepSeek-v2-Lite. Under uniform allocation every micro-expert receives the same bitwidth; under DartMoQP, higher bitwidths are concentrated in high-sensitivity regions while low-sensitivity regions receive lower bitwidths or are pruned entirely (0-bit). This morphology is the structural signature of the budget transfer mechanism: at the same average bpw, bits saved on low-sensitivity micro-experts are moved to units with higher marginal gain.

\subsection{Random Seed Fluctuation and Mixed Precision Suppression Effect}
\label{app:seed_sensitivity}

\begin{figure}[h]
\centering
\includegraphics[width=0.46\textwidth]{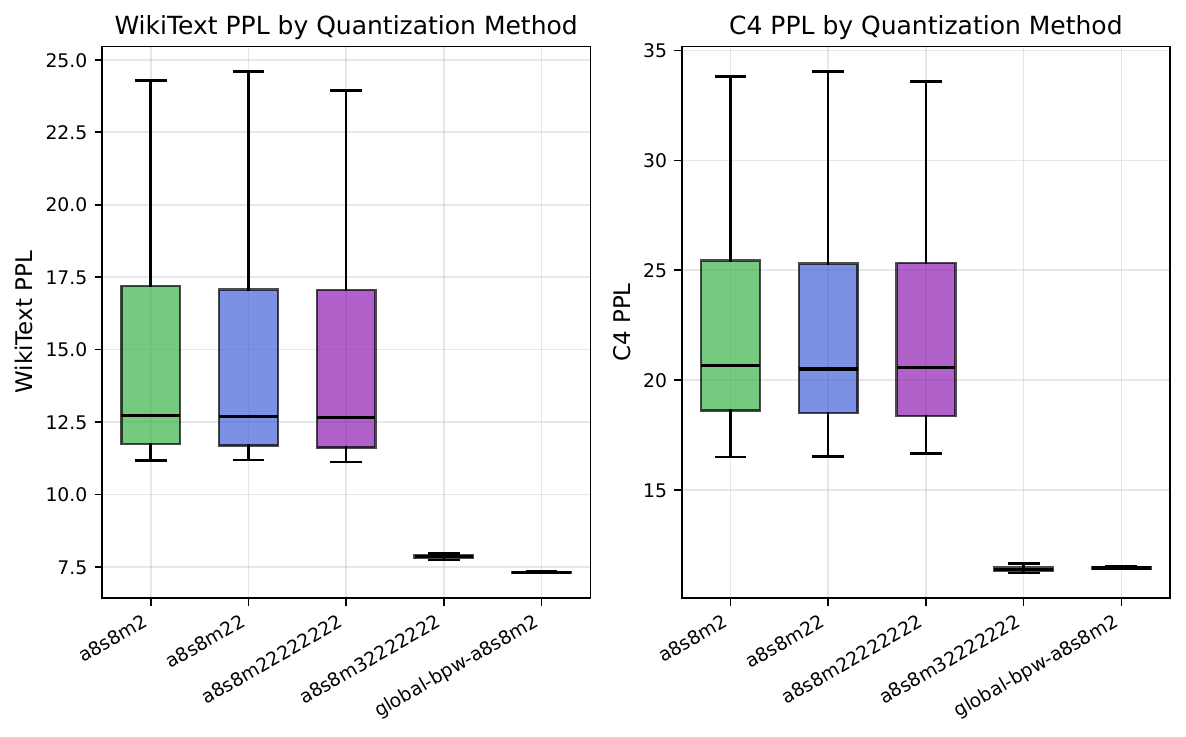}
\caption{WikiText2 PPL distribution of DeepSeek-v1-MoE under 32 random seeds (TurboQuant, 1.5 bpw). Uniform quantization exhibits wide fluctuations; micro-expert mixed precision reduces both the median PPL and the spread as a side effect of protecting high-sensitivity units.}
\label{fig:results_seed_influence_ppl_boxplot_deepseekv1}
\end{figure}

TurboQuant uses random orthogonal rotation for vector quantization, so its quantization error is affected by random seeds. The magnitude of this seed-induced variation, however, differs considerably across models: some models exhibit substantial PPL fluctuations under uniform quantization, while others show almost none. This cross-model variation is itself informative, and points to a unified mechanism rooted in sensitivity heterogeneity.

The phenomenon mirrors the outlier channel problem in KV cache quantization research: a small number of high-sensitivity channels dominate overall distortion. In MoE expert weights, the same principle holds: when neuron sensitivity follows a strongly skewed distribution, a handful of high-sensitivity neurons contribute disproportionately to total quantization loss and are more susceptible to random rotation. Changes in their quantization errors across seeds amplify to the expert output level and become the main source of PPL variation. Conversely, when the sensitivity distribution is more uniform, random rotation errors are spread evenly across many neurons, and the net effect on PPL remains small.

From this perspective, micro-expert mixed precision interacts with seed variation not through a dedicated stability mechanism, but as a natural consequence of budget transfer: by allocating higher bitwidth to high-sensitivity micro-experts and lower bitwidth or 0-bit to low-sensitivity ones, DP search prioritizes the very units that drive both average loss and seed-induced fluctuation. In models where baseline fluctuation is large, this yields two benefits under the same average bpw: lower median PPL and narrower fluctuation ranges. In models where baseline fluctuation is already small, the primary effect is accuracy improvement, with little additional change in variance.

Beyond the six-seed comparison in the main text (Table~\ref{tab:seed_stability}), Figure~\ref{fig:results_seed_influence_ppl_boxplot_deepseekv1} summarizes an additional 32-seed analysis on DeepSeek-v1-MoE across different slicing granularities and mixed-precision configurations.

Uniform quantization produces a wide PPL distribution, reflecting high sensitivity to random rotation. After introducing micro-expert mixed precision, the median PPL decreases and both the interquartile and full ranges are substantially narrowed. This shows that, when seed variation is driven by a skewed sensitivity distribution, differentiated bitwidth allocation mitigates fluctuation as a side effect of targeting marginal loss reduction. Since the main-table TurboQuant baselines use a fixed rotation seed ($42+l$), and uniform quantization is the side with the large seed-induced spread, the main-table comparisons are, if anything, conservative for DartMoQP.

Table~\ref{tab:appendix_seed_olmoe} extends the rotation-seed analysis to OLMoE-7B, varying the seed over 42--44 at 1.0 and 2.0 bpw with full downstream evaluation. At 2.0 bpw the Wiki PPL standard deviation is 0.05 and the downstream average moves by only $\pm$0.006, so the comparisons reported in the main tables are not artifacts of a particular rotation seed. At 1.0 bpw the spread widens (Wiki PPL $\pm$0.28) but stays well below the cross-method gaps at that bitrate. MNLI and BoolQ fluctuate more than the remaining tasks, consistent with their higher per-seed variance.

\begin{table}[h]
\centering
\small
\begin{tabular}{lcc}
\toprule
 & 1.0 bpw & 2.0 bpw \\
\midrule
Wiki PPL & 22.29 $\pm$ 0.28 & 12.29 $\pm$ 0.05 \\
ARC-C    & 0.333 $\pm$ 0.009 & 0.493 $\pm$ 0.011 \\
ARC-E    & 0.565 $\pm$ 0.003 & 0.744 $\pm$ 0.004 \\
PIQA     & 0.614 $\pm$ 0.010 & 0.751 $\pm$ 0.003 \\
BoolQ    & 0.601 $\pm$ 0.029 & 0.728 $\pm$ 0.023 \\
Wino     & 0.578 $\pm$ 0.010 & 0.684 $\pm$ 0.010 \\
MNLI     & 0.364 $\pm$ 0.010 & 0.494 $\pm$ 0.039 \\
Hella    & 0.438 $\pm$ 0.002 & 0.692 $\pm$ 0.002 \\
MMLU     & 0.290 $\pm$ 0.008 & 0.445 $\pm$ 0.002 \\
Avg.     & 0.473 $\pm$ 0.007 & 0.629 $\pm$ 0.006 \\
\bottomrule
\end{tabular}
\caption{Rotation-seed robustness of IPE-TQ-DP on OLMoE-7B: mean $\pm$ standard deviation over rotation seeds 42, 43, and 44.}
\label{tab:appendix_seed_olmoe}
\end{table}

\subsection{Calibration Dataset Considerations}
\label{app:calibration_dataset}

All experiments in this paper use the Wikipedia calibration dataset, which has become the de facto standard in the LLM quantization literature. GPTQ\cite{gptq2022}, AWQ\cite{awq2024}, and most subsequent work all calibrate on Wikipedia, which allows direct comparison with published baselines. We evaluate on C4 and downstream tasks that do not overlap with the calibration set, so validation data is not used to shape the quantization scheme.

The role of calibration data differs substantially across quantization paradigms, and understanding these differences helps contextualize our choice. GPTQ\cite{gptq2022} uses calibration activations to construct the Hessian and performs per-weight quantization with error compensation, so the calibration set directly shapes the final quantized weights. Exllama-V3 follows a similar but stronger dependence pattern, using Hessian-weighted error to guide tile-level trellis and codebook search, making it particularly sensitive to the source and scale of calibration data. Pure TurboQuant\cite{turboquant2025}, by contrast, is data-agnostic at the quantization stage: the final quantized weights depend only on the original weights, the random rotation matrix, and the codebook, with no calibration data involved. Our TQ-IP variant falls in between: the quantization stage remains data-agnostic, but calibration data is used to estimate neuron sensitivity via activation-space inner-product distortion, which indirectly affects ranking, slicing, and bitwidth allocation.

Against this backdrop, our choice of a single calibration set (Wikipedia) serves three purposes. First, this work focuses on validating the unified framework and search algorithm rather than searching for the optimal calibration strategy, so a standard dataset suffices for methodological comparison. Second, aligning with the calibration setup used by GPTQ, AWQ, and follow-up work ensures that comparisons with published baselines are fair. Third, using distinct datasets for calibration (WikiText2) and evaluation (C4 and downstream benchmarks) avoids any risk of validation data leaking into the calibration process, which could inflate apparent performance. The WikiText2 perplexity reported in the main tables is thus an in-domain reference, with C4 and the downstream tasks providing the held-out evaluation.

We close with two practical robustness checks on DeepSeek-v2-Lite at 1.0 bpw with IPE-TQ-DP. Calibrating on C4 instead of WikiText2 moves the error in the expected direction: C4 perplexity improves from 18.44 to 14.39, while WikiText2 perplexity degrades from 9.04 to 12.08, consistent with the calibration set steering the sensitivity estimates behind the allocation. Varying the calibration seed over 42--45 with fixed rotation seeds yields $8.82 \pm 0.15$ WikiText2 and $18.64 \pm 0.18$ C4 perplexity, far below the rotation-seed spread that uniform quantization shows under the same backend (Appendix \ref{app:seed_sensitivity}). A systematic study of calibration data diversity and sample efficiency across quantizer paradigms remains future work.

\subsection{Analysis of GEMQ 1 bpw Divergence on DSv1}
\label{app:gemq_collapse}

At 1.0 bpw on DeepSeek-v1-MoE, GEMQ produces numerically divergent perplexity (tens of millions on WikiText2 and over 100 million on C4) while downstream task accuracy remains in a reasonable range. This apparent contradiction is not an artifact of measurement but a position-dependent failure mode of 1-bit expert quantization, which we analyze below.

\paragraph{Position-dependent error accumulation.}
We examine per-token negative log-likelihood (NLL) along the 2048-token evaluation sequences. For the first ~1500 tokens, per-position NLL stays within a normal range comparable to other methods. Beyond approximately position 1500, however, the prediction distribution gradually collapses toward a fixed token, and per-token NLL rises sharply. Since perplexity is the exponential of mean NLL, even a modest number of high-NLL positions at the tail can inflate the overall PPL to extreme values. The mean NLL reaches approximately 18, which exponentiates to the tens-of-millions PPL values observed in Table~\ref{tab:results_1bpw}.

This pattern is consistent with \emph{error accumulation along context}: 1-bit quantization of MoE experts introduces large per-step distortion that compounds through the recurrent self-attention and FFN layers. Early in the sequence, residual representations are still close to the unquantized manifold, so predictions remain stable. As context grows, the accumulated quantization error drifts the internal representations away from their typical distribution, eventually causing the output logits to degenerate.

\paragraph{Disappearance above 1 bpw.}
The phenomenon is sharply bitwidth-dependent. At 1.125 bpw (a mere 12.5\% increase in bit budget), the divergence disappears entirely: PPL drops to 16.61 (WikiText2) and 30.29 (C4), well within the normal range. This shows that the divergence is a boundary effect of operating at exactly 1 bpw with expert-level allocation and no intra-expert pruning, not a fundamental limitation of GEMQ at slightly higher bitrates. It also illustrates why the ability to prune trivial units (0-bit) rather than force them to 1-bit is crucial at ultra-low bitwidths: 1-bit neurons that contribute nothing but error can be removed entirely, eliminating their contribution to position-dependent accumulation.

\paragraph{Why downstream tasks are less affected.}
The downstream benchmarks we evaluate consist primarily of multiple-choice questions with relatively short input contexts, well under the ~1500-token threshold where divergence sets in. Since these tasks never enter the unstable tail region, the model's predictions remain representative and accuracy does not collapse to the same degree as PPL. This explains the seemingly paradoxical observation that a method can have a PPL in the tens of millions while still achieving non-trivial downstream accuracy. We note that this PPL--task decoupling is specific to short-context evaluations; for long-context generation or retrieval tasks, the position-dependent divergence would likely cause more visible degradation.

We include GEMQ's 1 bpw result for completeness and transparency, but caution against interpreting it as a representative measure of the method's capability at higher bitrates.

\subsection{Limitations and Future Work}
\label{app:future_works}

\subsubsection{Known Limitations}

Although DartMoQP performs well across the evaluated models and bitwidth ranges, several limitations are worth noting explicitly.

First, the continuous micro-expert constraint used by our DP search is an approximation. While sorting by sensitivity yields near-optimal allocations with only minor local crossovers, we do not provide a strict theoretical bound on the optimality gap, and the quality of the approximation may vary across architectures and bitwidth regimes.

Second, the log-domain quadratic fit and 0-bit extrapolation, while robust across most of our evaluated models, show a notable outlier on Qwen3-30B-A3B, which exhibits both higher violation rates and more severe underestimation of pruning loss. This suggests that larger or deeper models may have more complex distortion-rate behavior in the low-bit regime that the quadratic approximation does not fully capture. The underlying cause (whether it is model size, architectural choices, training dynamics, or a combination) remains an open question.

Third, the effect of mixed-precision allocation on seed-induced fluctuation varies across models. On models with strongly skewed sensitivity distributions, mixed precision substantially reduces TurboQuant's PPL variance as a side benefit; on models with more uniform distributions, the effect is minimal. We have provided a qualitative explanation based on sensitivity heterogeneity, but a quantitative, predictive model of when and why fluctuation occurs across different model architectures is still lacking.

\subsubsection{Future Directions}

Beyond these known limitations, several directions merit further investigation. Expert-level bpw budget allocation is currently set manually; developing automated allocation methods based on per-expert importance or layer-wise sensitivity profiles would further reduce manual tuning. Evaluating the framework on larger-scale MoE models (beyond the 7--30B parameter range studied here) would help establish whether the observed patterns, including both the quadratic fit and the Qwen3-30B outlier, scale predictably with model size. Another direction concerns continued adaptation: pruning and bitwidth allocation fix the capacity a model retains once tasks evolve, a retention--plasticity trade-off studied in class-incremental learning\cite{gao2025knowledge}; how distortion-law pricing can coexist with knowledge-memorization strategies remains open. Finally, exploring co-optimization with hardware architectures and inference-specialized hardware could further improve the deployment efficiency of mixed-precision MoE models.

\end{document}